\RequirePackage{fix-cm}
\documentclass[10pt,twocolumn,letterpaper]{article}
\usepackage[pagenumbers]{cvpr}
\usepackage{amsmath,amssymb,booktabs,tabularx,graphicx}
\usepackage[export]{adjustbox}
\usepackage{placeins}
\usepackage{needspace}
\usepackage{multirow}
\usepackage{colortbl}
\usepackage{microtype}
\usepackage{fontawesome5}
\definecolor{cvprblue}{rgb}{0.21,0.49,0.74}
\usepackage[breaklinks,colorlinks,allcolors=cvprblue]{hyperref}
\def\confName{CVPR}
\def\confYear{2027}
\title{BioThread: Tracing Claim--Evidence Reasoning in Biomedical Scientific Figures}
\author{%
Chenyue Li\quad
Xiaoxiao Sun\quad
Huangqingbo Sun\quad
Yuwei Yang\\
Elaine Sui\quad
Qinlin Zhao\quad
Emma Lundberg\quad
Serena Yeung-Levy\\[0.5em]
Stanford University
}
\date{}
\begin{document}
\addtocontents{toc}{\protect\setcounter{tocdepth}{-1}}
\maketitle
\raggedbottom

\begin{abstract}

Conclusions in biomedical research papers often depend on integrating results from multiple experiments reported across different figures. Vision-language models could help researchers synthesize this evidence by explaining how individual experimental results support a broader conclusion. This requires identifying relevant evidence, interpreting results in their experimental context, and preserving the strength and scope of the conclusions they support. Existing benchmarks evaluate scientific figure understanding through question answering and claim verification, but provide limited diagnosis of these capabilities and whether generated conclusions exceed the supporting evidence. 
To address this gap, we introduce \textbf{BioThread}\footnote{\normalfont\sffamily\fontsize{9}{11}\selectfont%
\href{https://huggingface.co/datasets/Charlotte188/BioThread}{\faDatabase\hspace{0.35em}\textbf{Dataset}\, (Hugging Face)}%
\hspace{0.7em}{\color{black!35}\textbar}\hspace{0.7em}%
\href{https://github.com/JigglypuffStitch/BioThread}{\faGithub\hspace{0.35em}\textbf{Code}\, (GitHub)}}, a benchmark of 2,870 tasks from 549 bioRxiv papers spanning 15 biological research areas.
By pairing \textit{Direct} evaluation of complete answers with \textit{Stepwise} assessment of evidence interpretation and conclusion generation, BioThread helps diagnose where models struggle and whether their conclusions exceed the supporting evidence.
Evaluation of 11 proprietary and open-weight vision-language models reveals gaps in both respects: identifying relevant panels does not ensure complete observation extraction, and conclusions may cover all required core claims yet overstate what the evidence supports.
To investigate ways to mitigate these limitations, we develop \textbf{ARICA} (Adaptive Reading and Integrated Cross-figure Analysis), a training-free agentic method that combines targeted panel inspection, experiment-specific reading skills, and structured evidence integration. 
 Across three VLM backbones, ARICA improves complete-answer accuracy in both formats, with Stepwise gains of \textbf{3.35--14.89} percentage points.
\end{abstract}

\begin{figure}[!t]
\centering
\includegraphics[width=\columnwidth]{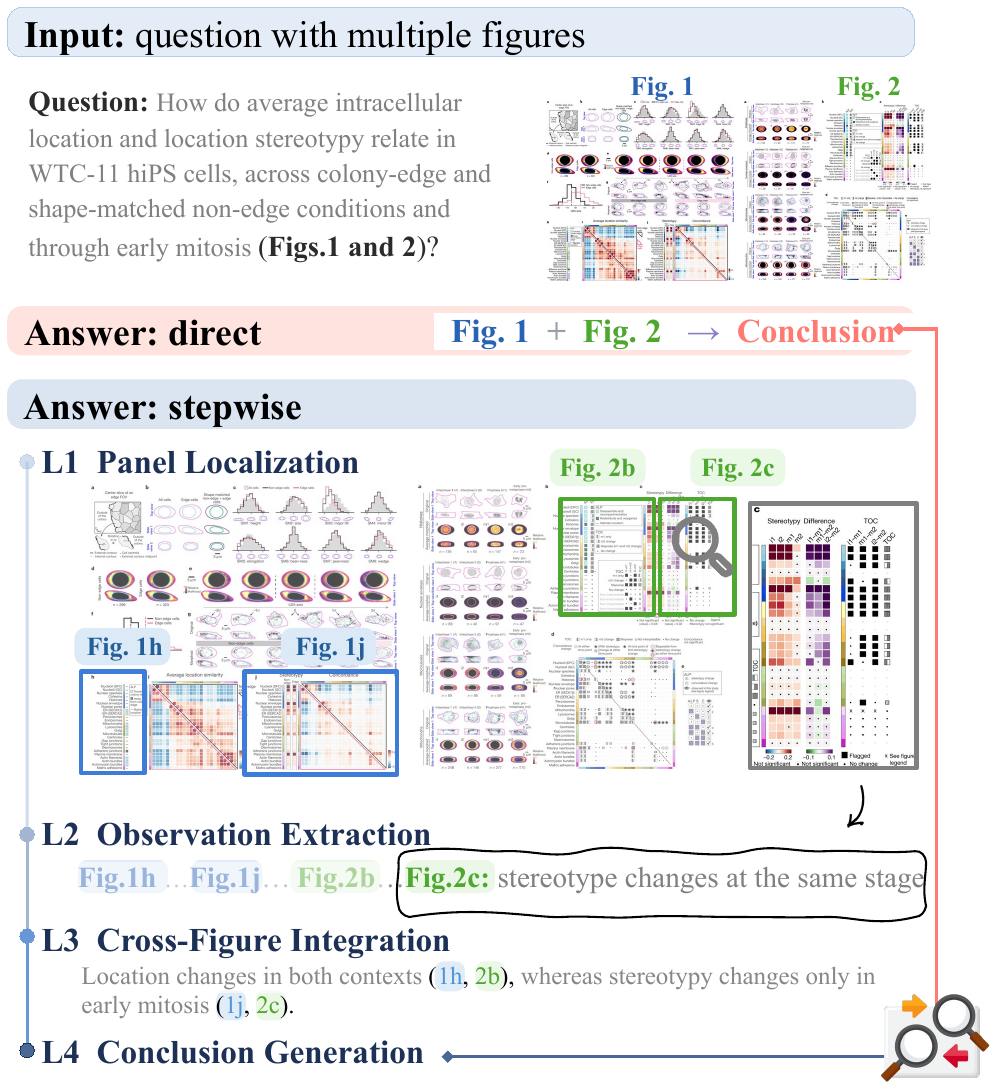}
\caption{\textbf{BioThread task definition.} Direct and Stepwise use the same biological question and source figures. Direct requests an integrated answer containing figure-level observations as supporting evidence and a conclusion. Stepwise explicitly requests panel localization (L1), observation extraction (L2), cross-figure integration (L3), and conclusion generation (L4), scored separately within one response. Source figures are from Viana et al.~\cite{viana2023integrated}.}
\label{fig:task_definition}
\end{figure}

\begin{table*}[!t]
\centering
\footnotesize
\setlength{\tabcolsep}{2.5pt}
\renewcommand{\arraystretch}{1.02}
\caption{\textbf{Comparison with recent scientific visual benchmarks.}
We compare task settings and evaluation scope, including structured ground truth, component-level assessment, and checks on conclusion claim strength.}
\label{tab:benchmark_comparison}
\begin{tabularx}{\textwidth}{@{}l r l l c c c c c >{\raggedright\arraybackslash}X@{}}
\toprule
\textbf{Benchmark} & \textbf{\#Cases} & \textbf{Domain} & \shortstack[l]{\textbf{Visual}\\\textbf{material}} & \shortstack{\textbf{Multi-}\\\textbf{figure}} & \shortstack{\textbf{Open-}\\\textbf{ended QA}} & \shortstack{\textbf{Structured}\\\textbf{ground truth}} & \shortstack{\textbf{Capability}\\\textbf{breakdown}} & \shortstack{\textbf{Claim}\\\textbf{strength}} & \textbf{Purpose} \\
\midrule
CharXiv~\cite{wang2024charxiv} & \shortstack[r]{2,323} & Multi-domain & Charts & $\times$ & $\checkmark$ & $\times$ & $\times$ & $\times$ & Chart understanding \\
SPIQA~\cite{pramanick2024spiqa} & \shortstack[r]{270,194} & Computer science & Figures \& tables & $\checkmark$ & $\checkmark$ & $\times$ & $\times$ & $\times$ & Scientific QA \\
MuSciClaims~\cite{lal2025musciclaims} & \shortstack[r]{1,515} & Bio/Chem/Physics & Figures & $\times$ & $\times$ & $\times$ & $\times$ & $\times$ & Claim verification \\
SciClaimEval~\cite{ho2026sciclaimeval} & \shortstack[r]{1,664} & ML/NLP/Medicine & Figures \& tables & $\times$ & $\times$ & $\times$ & $\times$ & $\times$ & Claim verification \\
Sci-MMR~\cite{li2026scimmr} & \shortstack[r]{235} & Multi-domain & Figures & $\checkmark$ & $\checkmark$ & $\checkmark$ & $\times$ & $\times$ & Argument reconstruction \\
\midrule
\textbf{BioThread (ours)} & \shortstack[r]{\textbf{2,870}} & \textbf{Biology (15 fields)} & \textbf{Figures} & $\checkmark$ & $\checkmark$ & $\checkmark$ & $\checkmark$ & $\checkmark$ & \textbf{Conclusion generation} \\
\bottomrule
\end{tabularx}
\end{table*}

\section{Introduction}
\label{sec:introduction}

Conclusions in biomedical studies are typically drawn by combining results from complementary experiments across multiple figures in research papers. Language-model agents already support literature synthesis~\cite{asai2026openscholar,skarlinski2024paperqa2} and biological research~\cite{gottweis2026coscientist,swanson2025virtuallab}. Vision-language models (VLMs) that can interpret figures could help researchers synthesize experimental evidence and understand how individual results support a broader conclusion~\cite{li2026scimmr}. To provide useful support, models must identify the relevant experimental comparisons, interpret them in the context of their conditions and controls, and explain how the results jointly support a conclusion. This explanation should also preserve the strength and scope of the experimental evidence, so that researchers can assess how confidently to rely on a conclusion and whether it applies beyond the conditions tested.

Evaluating these abilities is challenging because an incorrect or incomplete conclusion can arise from various limitations. A model may overlook relevant panels, misinterpret experimental observations, or fail to connect observations across figures. Although these failures can lead to similar answers, they reflect distinct capabilities that overall answer accuracy cannot distinguish. Moreover, a conclusion can include all required content yet overstate its implications, for example by presenting an observed association as a causal relationship. As summarized in Table~\ref{tab:benchmark_comparison}, existing benchmarks evaluate scientific visual question answering~\cite{pramanick2024spiqa,wang2024charxiv}, multimodal claim verification~\cite{ho2026sciclaimeval,lal2025musciclaims}, and evidence-grounded argument reconstruction~\cite{li2026scimmr}.
Recent benchmarks also examine fine-grained method-diagram understanding~\cite{wu2026scifigbench} and evidence-aligned multi-image biomedical reasoning~\cite{zhao2026sorbe}. 
However, these evaluations provide limited diagnosis of where evidence interpretation fails and whether conclusions overstate the evidence even when they contain all required core claims.

To address this gap, we introduce \textbf{BioThread}, a benchmark for evaluating how VLMs interpret evidence across biomedical figures and derive conclusions supported by that evidence. Given a biological question and its source figures, models must interpret the results and explain what the experiments collectively establish. BioThread contains \textbf{2,870 tasks} drawn from 549 bioRxiv papers across 15 biological research areas, including cancer biology, cell biology, and neuroscience. Each question has a ground-truth answer linking observations across figures to a supported conclusion, while models receive only the question and original figure images, without captions or paper text.

Figure~\ref{fig:task_definition} shows BioThread's paired \textbf{Direct} and \textbf{Stepwise} assessments of this task. Direct asks for an integrated answer containing figure-level observations as supporting evidence and a conclusion, leaving the model to organize its analysis. To diagnose where models struggle, Stepwise explicitly requests panel localization (L1), observation extraction (L2), cross-figure integration (L3), and conclusion generation (L4). These components are scored separately within one response, distinguishing failures in each of these steps. By further comparing direct and stepwise responses to the same question, we can connect overall answer quality with the specific difficulties revealed by explicitly requesting each reasoning component. In both formats, we assess whether the conclusion contains all required core claims and whether its claims exceed the strength or scope of the supporting evidence.

We evaluate 11 proprietary and open-weight VLMs and find persistent difficulties even among the strongest models. Models can identify relevant panels while failing to extract the experimental observations needed for a complete interpretation. Even when conclusions contain every required core claim, we still observe statements that go beyond what the experiments establish. These results identify distinct limitations in observation extraction (L2) and conclusion generation (L4), showing that core-claim coverage alone is insufficient to assess scientific interpretation.

To examine whether explicit evidence reading improves performance, we develop \textbf{ARICA} (Adaptive Reading and Integrated Cross-figure Analysis), a simple, training-free agentic method that separates experimental reading from conclusion generation. ARICA first identifies relevant panels and then applies experiment-specific reading skills to extract observations. It organizes these observations into structured evidence while retaining their conditions, controls, and sources, so that the final answer can link observations across figures with access to the underlying comparisons. Across three VLM backbones, ARICA improves Stepwise observation recovery and complete-answer accuracy in both formats. It also outperforms PyVision and Zoom-Refine on these metrics across the two backbones used for comparison. Together, these results support explicit evidence reading and organization as a promising direction for improving scientific figure interpretation.

Our main contributions are as follows.
\begin{itemize}
\item \textbf{BioThread benchmark.} We introduce 2,870 tasks with complementary Direct and Stepwise formats for evaluating scientific figure interpretation, combining overall answer assessment with component-level diagnosis and separate evaluation of conclusion content and claim strength.
\item \textbf{Systematic evaluation.} Across 11 VLMs, we identify incomplete observation extraction despite correct panel localization and conclusion overstatement despite complete core-claim coverage.
\item \textbf{ARICA agentic method.} We develop a training-free method combining experiment-specific reading and structured evidence integration, improving observation extraction and complete-answer accuracy across multiple VLMs.
\end{itemize}

\section{Related Work}
\label{sec:related}

\noindent\textbf{Scientific figure understanding.}
Existing benchmarks study chart and graph reasoning~\cite{masry2022chartqa,li2023scigraphqa,wang2024charxiv}, paper-level question answering~\cite{dasigi2021qasper,pramanick2024spiqa}, and scientific figure interpretation~\cite{roberts2024scifibench}. Beyond overall answer accuracy, MM-Vet~\cite{yu2024mmvet} and BLINK~\cite{fu2024blink} assess multimodal capabilities and visual perception. More recent work examines reasoning over scientific method diagrams~\cite{wu2026scifigbench} and multi-step biomedical image reasoning~\cite{zhao2026sorbe}. BioThread extends this line of evaluation to experimental inference, examining how observations from multiple biological figures support scientific conclusions.

\noindent\textbf{Scientific evidence and claim evaluation.}
SciFact~\cite{wadden2020scifact} evaluates scientific claim verification using textual evidence, while MuSciClaims~\cite{lal2025musciclaims} and SciClaimEval~\cite{ho2026sciclaimeval} extend verification to multimodal evidence. FActScore~\cite{min2023factscore} and HallusionBench~\cite{guan2024hallusionbench} investigate factuality and hallucination in generated responses. Closely related, Sci-MMR~\cite{li2026scimmr} evaluates scientific reasoning through argument graphs connecting visual evidence, scientific knowledge, and intermediate claims. BioThread instead evaluates scientific conclusions generated from experimental figures, distinguishing the coverage of required findings from claims that exceed the available evidence. It also evaluates each reasoning step separately to identify where the interpretation fails.

\noindent\textbf{Tool-augmented visual reasoning.}
Prior methods use generated programs for visual reasoning~\cite{gupta2023visprog,suris2023vipergpt}, guided visual search~\cite{wu2024vstar}, and dynamically constructed tools~\cite{zhao2025pyvision}. Others introduce visual region markers or intermediate sketches for grounding and reasoning~\cite{yang2023som,hu2024visualsketchpad}. ARICA builds on tool-augmented visual reasoning by combining targeted panel inspection, experiment-specific reading skills, and structured evidence for cross-figure experimental inference.

\begin{figure*}[!t]
\centering
\includegraphics[width=\textwidth]{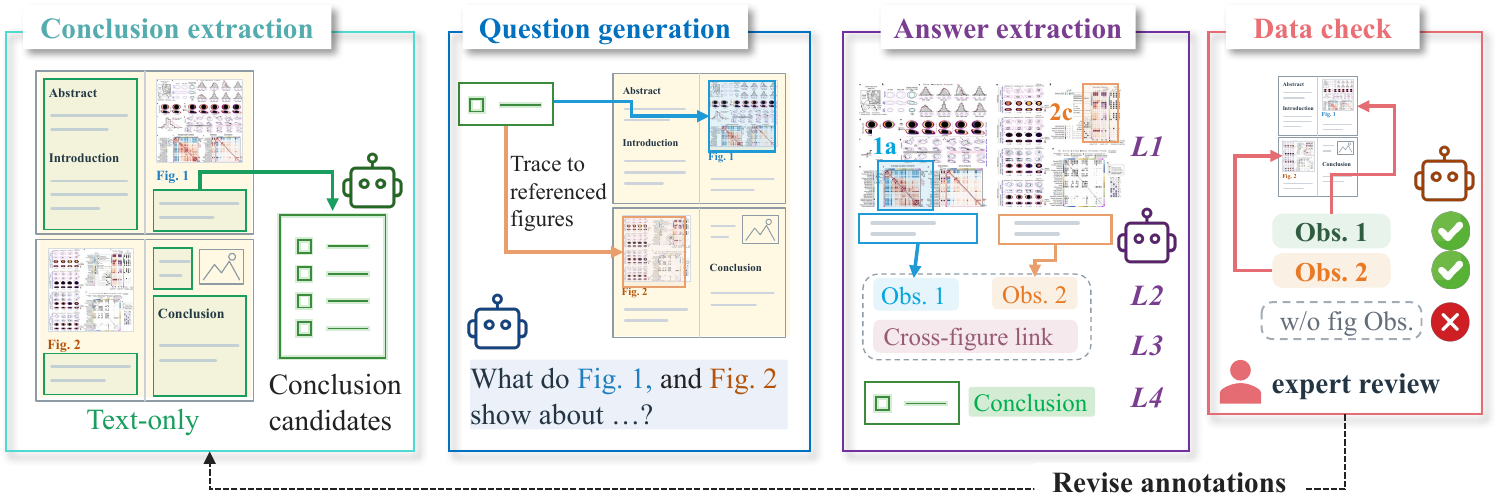}
\caption{\textbf{BioThread dataset construction.} The four stages extract conclusions from source papers, generate multi-figure questions, construct ground-truth answers linking panels, observations, cross-figure relations, and conclusions, and check annotation quality. Automated checks use manuscript text and figure captions, while experts review scientific validity and whether the figures support the intended conclusions.}
\label{fig:construction}\end{figure*} 

\section{Dataset and Benchmarking}
\label{sec:dataset}

BioThread evaluates whether models can identify relevant evidence in biomedical figures, draw conclusions supported by that evidence, and calibrate those conclusions to reflect the evidence’s strength and scope.

\subsection{Task Definition}
\label{sec:task}

Each task provides a biological question and enumerated figures from a biomedical research article, without figure captions or the manuscript text. The model must extract experimental observations relevant to the question and integrate evidence across figures to generate a supported conclusion.

Direct assessment requests a single response containing one key experimental observation per figure specified in the question, a separate conclusion, and an analysis of supporting evidence and unresolved issues. Stepwise assessment structures the response into four components: panel localization (L1), observation extraction (L2), cross-figure integration (L3), and conclusion generation (L4). The model identifies relevant panels, reports observations linked to their source panels, constructs cross-figure links explaining how the observations jointly support a conclusion, and provides a conclusion with supporting analysis (Figure~\ref{fig:task_definition}).

Direct and Stepwise assessments use identical questions, figures, and ground-truth conclusions. Supporting evidence comprises figure-level observations in Direct assessment and panel identifiers, experimental observations, and cross-figure links (L1--L3) in Stepwise assessment. We evaluate conclusions (L4 in Stepwise) separately for core-claim coverage and claim strength. Coverage measures whether all individually checkable ground-truth core claims are included, while claim strength measures whether claims exceed the strength or scope of the supporting evidence.

\subsection{Dataset Construction}
\label{sec:construction}
\label{sec:statistics}

We collect articles from fifteen bioRxiv research categories~\cite{sever2019biorxiv}, retaining only those with an abstract, a conclusion section, and available main figures referenced in the Results section. Figure~\ref{fig:construction} shows our four-stage dataset construction using GPT-5.6 Sol with medium reasoning effort to generate and audit annotations based on the manuscript main text and figure captions.

\noindent\textbf{Conclusion extraction.}
We extract scientific conclusions stated in the source papers, preserving their original wording and sentence identifiers, and group them by finding, subject, and condition.

\noindent\textbf{Question generation.}
Using these grouped conclusions, we construct candidate tasks, each comprising a question, background information, a minimal reference answer, and two to four independently checkable judgments about the experimental results. Each judgment specifies a subject, an experimental condition, and a relation reported in a Results sentence that references the corresponding figure. Each task requires evidence from at least two core figures, all of which must contribute information necessary to answer the question. The questions are formulated to avoid revealing the expected findings.

\noindent\textbf{Answer extraction.}
Each ground-truth answer contains supporting evidence and a conclusion. For Direct assessment, the supporting evidence consists of one experimental observation per core figure, preserving the main comparison, experimental condition, and direction of change. The conclusion integrates these observations while preserving the strength and scope of the authors’ claims. In a separate model call, we decompose the conclusion into up to three core claims with essential qualifiers and identify the strongest claim type: association, causality within the tested system, mechanism, or explicit generalization beyond that system. We also record the source wording used to determine claim strength and preserve uncertainty when mechanisms are proposed rather than established. The extracted core claims are not separately audited or edited.

For tasks with explicit panel references and corresponding panel descriptions in the figure captions, we also construct annotations for Stepwise assessment. These annotations identify relevant panels (L1), describe their experimental observations (L2), and specify one or two cross-figure links extracted from the corresponding Results passages and figure captions, explaining how the observations jointly support the conclusion (L3). The same conclusion used in Direct assessment serves as the ground truth for L4.

\noindent\textbf{Data check.} As shown in the last panel of Figure~\ref{fig:construction}, automated checks use the manuscript main text and figure captions to assess source support, question clarity, answer completeness, dependence on multiple figures, and claim strength. Questions are narrowed when needed, and failed annotations are revised once; tasks that still fail are excluded. Within each article, we consolidate equivalent targets and those subsumed by another target. A final support check removes unsupported, nonessential content and adds necessary supplementary figures from the same article when available. Tasks are excluded if required figures are unavailable or required answers depend on information found only in the manuscript text and absent from the supplied question and figures. Biomedical experts assess whether reference answers are supported by the question and figures alone. Detailed procedures and results, including annotation revisions and the handling of supplementary figures, are provided in the supplementary material.

The resulting benchmark contains 1,916 scientific targets from 549 biomedical research articles. Each target has a Direct assessment task, and 954 also have a corresponding Stepwise assessment task.

\begin{table*}[!t]
\centering\small
\setlength{\tabcolsep}{3.2pt}
\renewcommand{\arraystretch}{0.98}
\setlength{\aboverulesep}{1.5pt}
\setlength{\belowrulesep}{1.5pt}
\definecolor{btrule}{HTML}{A7ADB2}
\caption{\textbf{Benchmark performance (\%).}
Direct accuracy requires all required evidence and the conclusion to pass.
For Stepwise responses, L1--L4 report individual component accuracies,
while $\mathrm{All}_{1\text{--}k}$ reports the percentage of responses
passing all components from L1 through L$k$.
Bold marks the best score in each column within each model group, here and in subsequent tables.}
\label{tab:baseline}
\begin{tabularx}{\textwidth}{@{}l!{\color{btrule}\vrule width 0.35pt}>{\centering\arraybackslash}X!{\color{btrule}\vrule width 0.35pt}*{4}{>{\centering\arraybackslash}X}!{\color{btrule}\vrule width 0.35pt}*{3}{>{\centering\arraybackslash}X}@{}}
\toprule
\multirow{3}{*}{\textbf{Model}} & \textbf{Direct} & \multicolumn{7}{c}{\textbf{Stepwise}} \\
\cmidrule(lr){2-2}\cmidrule(lr){3-9}
 & \multirow{2}{*}{\shortstack{Complete\\answer}} & \multicolumn{4}{c}{\textbf{Individual accuracy}} & \multicolumn{3}{c}{\textbf{Joint accuracy}} \\
\cmidrule(lr){3-6}\cmidrule(lr){7-9}
 & & L1 & L2 & L3 & L4 & $\mathrm{All}_{1\text{--}2}$ & $\mathrm{All}_{1\text{--}3}$ & $\mathrm{All}_{1\text{--}4}$ \\
\midrule
\multicolumn{9}{@{}l}{\textbf{Proprietary models}} \\
\includegraphics[width=0.25cm,valign=c]{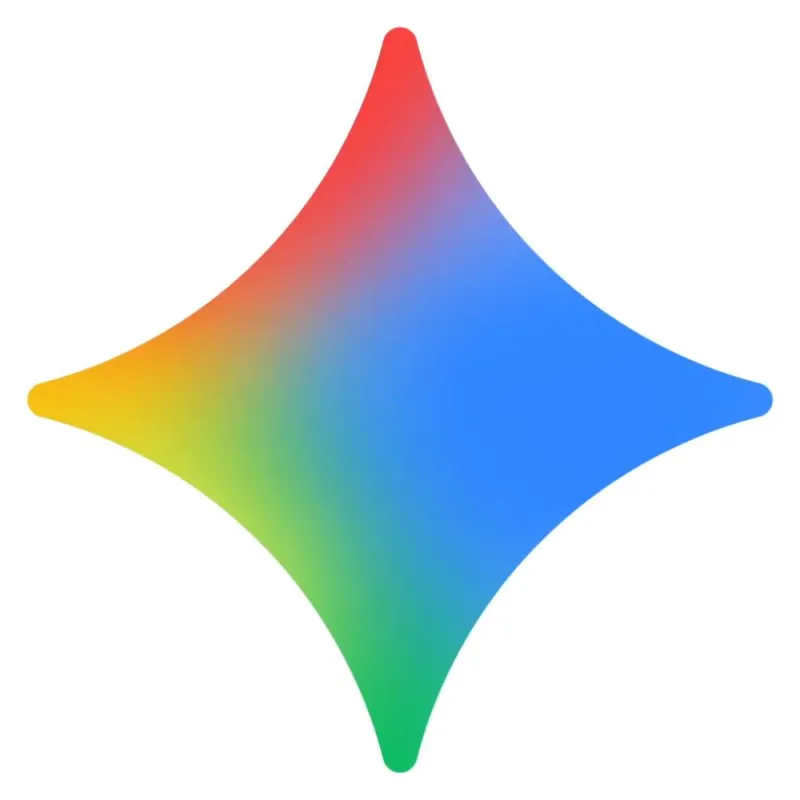}\hspace{0.35em}Gemini 4 Argon & \textbf{49.37} & \textbf{92.24} & \textbf{57.76} & \textbf{74.32} & \textbf{70.65} & \textbf{57.02} & \textbf{51.26} & \textbf{40.57} \\
\includegraphics[width=0.25cm,valign=c]{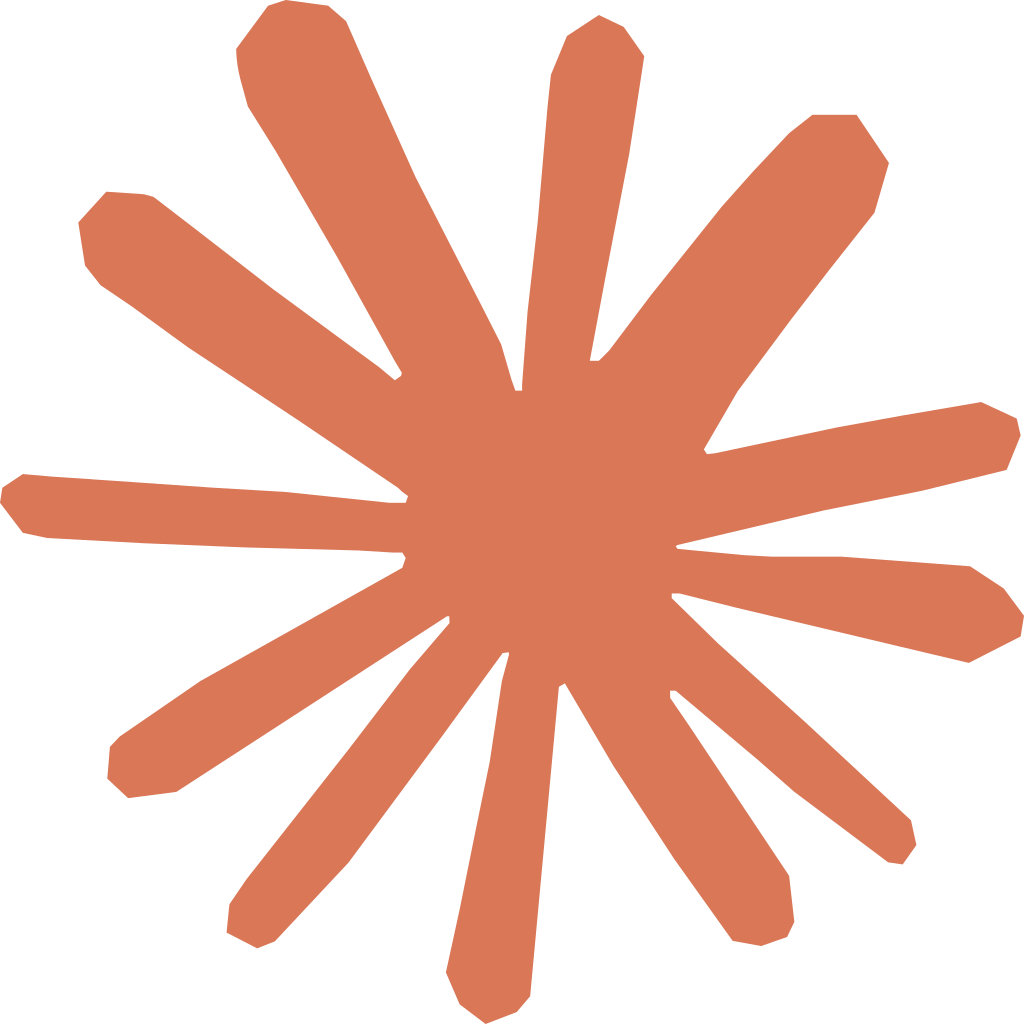}\hspace{0.35em}Claude Opus 5 & 44.62 & 87.11 & 54.93 & 58.07 & 69.29 & 54.09 & 40.57 & 32.08 \\
\includegraphics[width=0.25cm,valign=c]{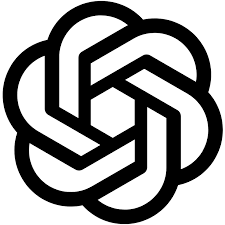}\hspace{0.35em}GPT-6 Astra & 40.24 & 85.53 & 47.06 & 57.65 & 63.31 & 46.33 & 36.58 & 26.73 \\
\includegraphics[width=0.25cm,valign=c]{figs/icons/claude.png}\hspace{0.35em}Claude Sonnet 5.5 & 39.87 & 69.60 & 41.30 & 48.43 & 57.13 & 41.19 & 31.13 & 22.64 \\
\includegraphics[width=0.25cm,valign=c]{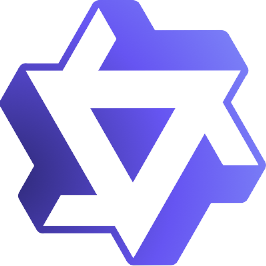}\hspace{0.35em}Qwen3.8-Flash & 37.63 & 88.99 & 41.19 & 44.86 & 59.12 & 40.57 & 27.36 & 19.39 \\
\includegraphics[width=0.25cm,valign=c]{figs/icons/openai.png}\hspace{0.35em}GPT-5.6 Sol & 36.90 & 80.50 & 37.32 & 54.72 & 59.75 & 37.11 & 29.14 & 21.59 \\
\includegraphics[width=0.25cm,valign=c]{figs/icons/gemini.png}\hspace{0.35em}Gemini 3.8 Flash & 33.09 & 77.88 & 35.64 & 54.09 & 55.03 & 35.32 & 29.87 & 21.28 \\
\includegraphics[width=0.25cm,valign=c]{figs/icons/gemini.png}\hspace{0.35em}Gemini 3.6 Flash & 30.27 & 70.44 & 25.58 & 49.27 & 50.21 & 25.47 & 22.75 & 16.14 \\
\midrule
\multicolumn{9}{@{}l}{\textbf{Open-weight models}} \\
\includegraphics[width=0.25cm,valign=c]{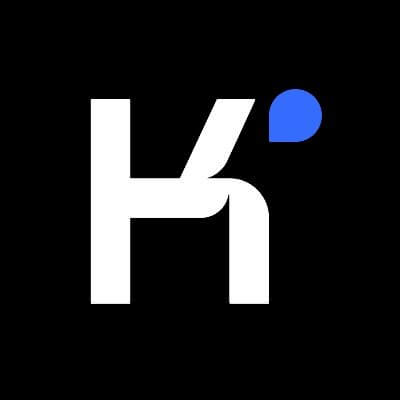}\hspace{0.35em}Kimi K2.6 & \textbf{33.51} & \textbf{73.90} & \textbf{27.78} & \textbf{44.03} & \textbf{54.30} & \textbf{27.46} & \textbf{21.07} & \textbf{14.26} \\
\includegraphics[width=0.25cm,valign=c]{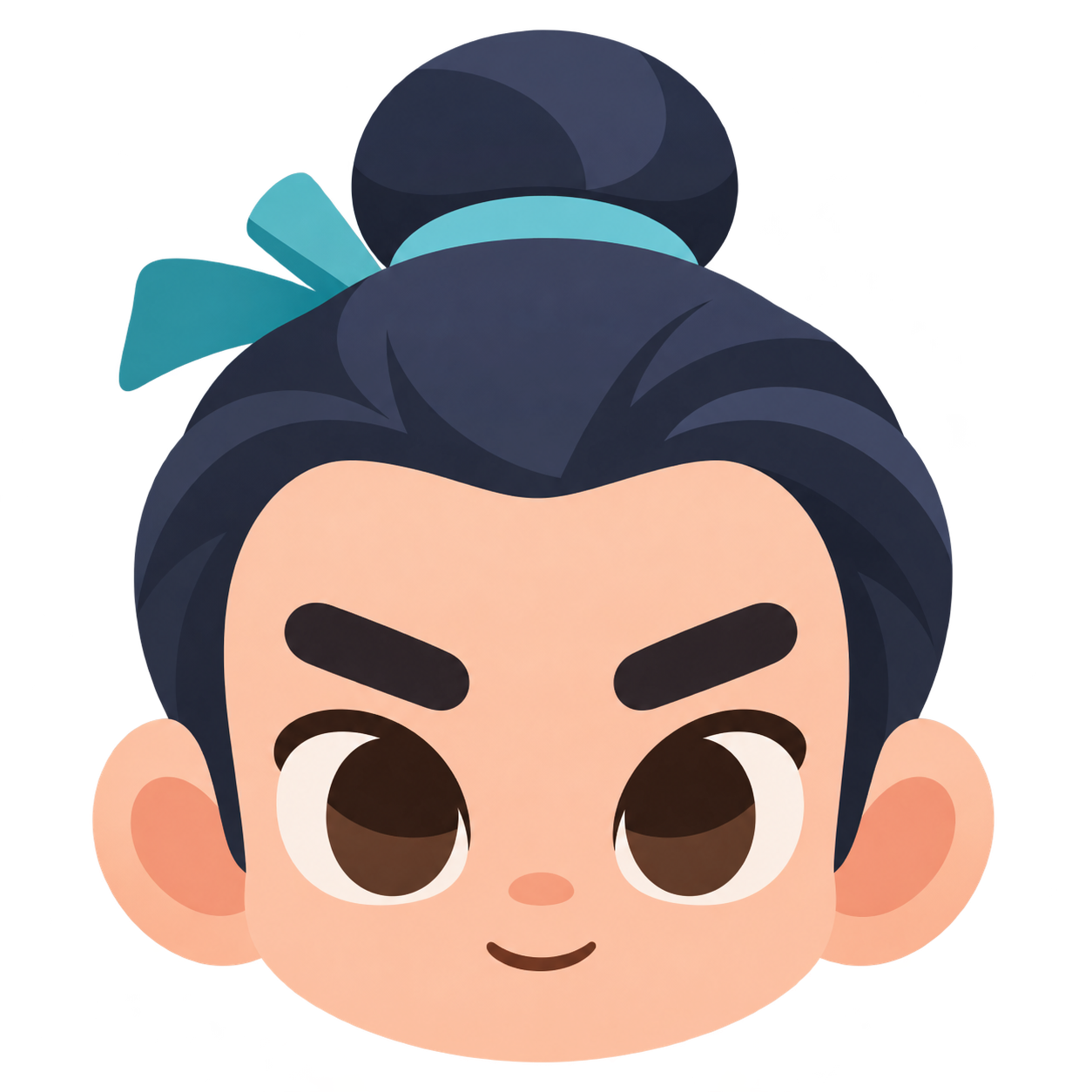}\hspace{0.35em}Intern-S2-Preview & 21.40 & 61.95 & 15.20 & 14.99 & 40.25 & 14.88 & 4.72 & 2.62 \\
\includegraphics[width=0.25cm,valign=c]{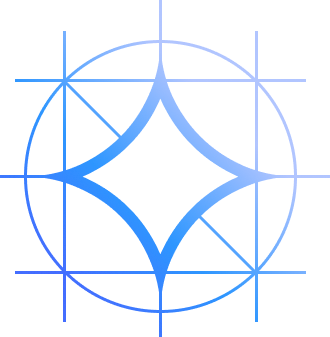}\hspace{0.35em}MedGemma 27B & 3.60 & 39.10 & 0.21 & 1.15 & 12.37 & 0.21 & 0.00 & 0.00 \\
\bottomrule
\end{tabularx}
\end{table*}

\subsection{Evaluation}
\label{sec:protocol}
\label{sec:reference}

\noindent\textbf{Supporting evidence evaluation.}
Each model provides one response per question and is instructed to limit its claims to what the evidence supports. We score panel localization (L1) programmatically and use DeepSeek-V4-Pro as a text-only grader to evaluate evidence content and conclusions~\cite{zheng2023judging,liu2023geval}. For Direct assessment, each evidence item is labeled present, overstated, missing, or contradicted. For Stepwise assessment, L1 requires all ground-truth panels to be identified, while allowing additional panels. L2 requires every ground-truth observation, with the correct experimental comparison, direction of change, and source panel. L3 requires each cross-figure link to explain the joint implication supported by a valid pair of panels. Alternative panels from the same figures are accepted only if their captions confirm that they report the same measurement or assay for the same experimental comparison. This ensures that unrelated observations cannot substitute for the required evidence. We also assess evaluator agreement on 100 Direct and 100 Stepwise responses using three additional graders. Please see the supplementary material for the full cross-evaluator validation results.

\noindent\textbf{Conclusion evaluation.}
In both formats, only the concluding sentence is evaluated, so correct content elsewhere cannot compensate for omissions. Each core claim is labeled present, missing, or contradicted, with claim strength assessed separately. A conclusion is overstated if it exceeds the strength or scope supported by the ground truth or presents a tentative claim as established. Cautious wording is accepted if all required content is preserved. Passing requires every core claim without overstatement.

\noindent\textbf{Score aggregation.}
A response in Direct assessment passes if every required evidence item and the conclusion pass, and no additional statement contradicts the source article. A response in Stepwise assessment passes only if all four components (L1--L4) pass within the same response. We report complete-answer accuracy for both formats, alongside component pass rates and item-level coverage. Please refer to the supplementary material for detailed grading rules.

\begin{figure}[!tb]
\centering
\includegraphics[width=0.90\columnwidth]{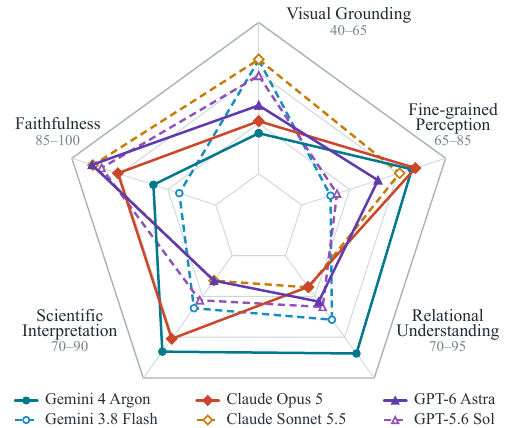}
\caption{\textbf{Model capability profiles.} The axes summarize six VLMs across five Stepwise capability measures, as defined in Sec.~\ref{sec:baselines}.
Each axis uses the score range shown below its label.}
\label{fig:capabilities}
\end{figure}

\begin{figure}[!tb]
\centering
\includegraphics[width=\columnwidth]{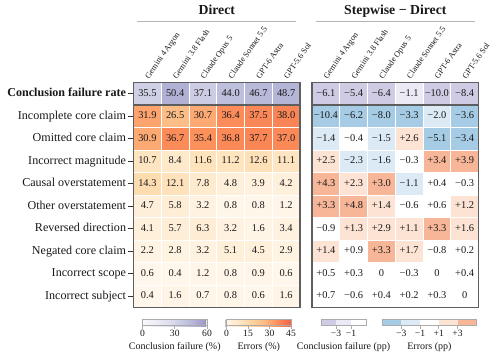}
\caption{\textbf{Conclusion error analysis.} Left: conclusion failure rates and primary error distributions for six VLMs in Direct assessment. Right: Stepwise minus Direct differences in percentage points. Conclusions are scored independently of supporting-evidence correctness. Failure rates use all scored responses, while error distributions use failed conclusions.}
\label{fig:errors}
\end{figure}

\subsection{Benchmark Performance}
\label{sec:baselines}
\label{sec:capabilities}
\label{sec:errors}

\noindent\textbf{Even the strongest model produces complete answers on fewer than half of the tasks.}
Table~\ref{tab:baseline} reports results for 11 base vision-language models. Gemini 4 Argon achieves the highest complete-answer accuracy in both assessment formats, scoring 49.37\% on Direct assessment and 40.57\% on Stepwise assessment, followed by Claude Opus 5 and GPT-6 Astra. These results show that generating complete answers remains challenging, even when Stepwise assessment explicitly requests each required component.

\noindent\textbf{Correct panel localization does not ensure complete observation extraction.}
In Stepwise assessment, Gemini 4 Argon identifies all required panels on 92.24\% of tasks but extracts all required experimental observations on only 57.76\%. Observation extraction (L2) is also the lowest-scoring component for Claude Opus 5 and GPT-6 Astra.

The higher L3 and L4 scores reflect distinct scoring requirements. L2 requires a complete and accurate account of the required experimental observations, whereas L3 and L4 assess cross-figure relationships and conclusions independently of whether L2 passes. Models may capture overall experimental trends and state correct relationships or conclusions without fully reporting the underlying observations. Thus, a correct conclusion does not necessarily imply a complete and accurate account of its supporting evidence.

\noindent\textbf{Capability profiles reveal different model strengths.}
Figure~\ref{fig:capabilities} summarizes five capabilities in Stepwise assessment. \emph{Visual Grounding} measures panel-selection F1; \emph{Fine-grained Perception} measures observation accuracy for correctly localized panels; and \emph{Relational Understanding} measures relation accuracy when both panels' observations are correct. \emph{Scientific Interpretation} measures the proportion of responses with complete conclusion content among those passing L1--L3. \emph{Faithfulness} measures the proportion of conclusions without overstatement among those with complete content. Gemini 4 Argon leads relational understanding and scientific interpretation, while Claude Opus 5 and Gemini 4 Argon perform best in fine-grained perception. Claude Sonnet 5.5 leads panel-selection F1, while GPT-6 Astra and Claude Sonnet 5.5 show the highest faithfulness.

\noindent\textbf{Incomplete or omitted core claims account for most conclusion failures.}
Figure~\ref{fig:errors} reports overall conclusion failure rates alongside the distribution of error types among failed conclusions. Across the six models and both assessment formats, missing or incompletely stated core claims account for most failures. These content errors are distinct from overstatement. Please refer to the supplementary material for further analysis of the relationship between supporting-evidence completeness and conclusion accuracy.

\subsection{Diagnostic Analysis}
\label{sec:diagnostics}
\label{sec:matched_inference}
\label{sec:observation_bottleneck}
\label{sec:missing_evidence}

\noindent\textbf{Complete conclusion content does not prevent overstatement.}
We focus on questions whose evidence supports association but not causality or a specific mechanism. We retain only questions on which Gemini 4 Argon, Claude Opus 5, and GPT-6 Astra all include every required core claim in their conclusions. This yields 340 Direct assessment questions and 208 Stepwise assessment questions.

Table~\ref{tab:strength} shows overstatement despite complete core-claim coverage. Gemini 4 Argon leads in overall accuracy but has the highest overstatement rates on these shared questions, exceeding GPT-6 Astra by 10.88 percentage points on Direct and 11.06 on Stepwise. Its differences from both other models remain statistically significant after Holm correction~\cite{holm1979simple} (see the supplementary material). These failures reflect unsupported causal or mechanistic claims rather than missing required conclusion content.

\begin{table}[!tb]
\centering\small
\setlength{\tabcolsep}{5pt}
\renewcommand{\arraystretch}{1.12}
\caption{\textbf{Conclusion overstatement rates (\%).}
The analysis includes 340 Direct and 208 Stepwise questions, selected separately, whose evidence supports association but not causal or mechanistic claims. All three models recover every required core claim on these questions. Lower is better. Rate differences are computed before rounding.}
\label{tab:strength}
\begin{tabular*}{\columnwidth}{@{\extracolsep{\fill}}lcc@{}}
\toprule
\textbf{Model} & \textbf{Direct (\%)} $\downarrow$ & \textbf{Stepwise (\%)} $\downarrow$ \\
\midrule
Gemini 4 Argon & 16.47 & 14.90 \\
Claude Opus 5 & 7.65 & 7.69 \\
GPT-6 Astra & \textbf{5.59} & \textbf{3.85} \\
\bottomrule
\end{tabular*}
\end{table}

\noindent\textbf{Observation extraction remains difficult with correct panels.}
To investigate this bottleneck, we examine whether models can complete each component when its prerequisites are supplied. On 100 randomly sampled Stepwise questions, we compare joint L1--L4 responses with separate component requests. Each separate request receives the ground-truth outputs of preceding components, except L1, which has no prerequisites; only the requested component is scored.

Table~\ref{tab:layerwise} shows L2 accuracy remains 49.0--64.0\% with ground-truth panels, whereas supplying both panels and observations raises L3 accuracy to 89.0--91.0\%. The L3 gain is significantly larger than the L2 gain for GPT-6 Astra and Claude Opus 5 after Holm correction~\cite{holm1979simple}. The pattern persists when L2 and L3 both initially fail (see the supplementary material).

These results motivate an intermediate stage between panel selection and cross-figure integration. This stage would extract the experimental comparisons, results, and relevant conditions from the selected panels, so that integration proceeds from explicit observations.

\begin{table}[!tb]
\centering\footnotesize
\setlength{\tabcolsep}{2pt}
\renewcommand{\arraystretch}{1.12}
\caption{\textbf{Component accuracy (\%) on 100 randomly sampled Stepwise questions.}
Original reports component accuracy from joint L1--L4 responses without supplied intermediate answers. +GT reports accuracy when each component is evaluated separately with the ground-truth outputs of preceding levels provided as input, as listed in the GT input column.}
\label{tab:layerwise}
\begin{tabular*}{\columnwidth}{@{\extracolsep{\fill}}llrrrrrr@{}}
\toprule
\multirow{2}{*}{\textbf{Level}} & \multirow{2}{*}{\textbf{GT input}} & \multicolumn{2}{c}{\textbf{GPT-6 Astra}} & \multicolumn{2}{c}{\textbf{Claude Opus 5}} & \multicolumn{2}{c}{\textbf{Gemini 4 Argon}} \\
\cmidrule(lr){3-4}\cmidrule(lr){5-6}\cmidrule(lr){7-8}
 & & Original & +GT & Original & +GT & Original & +GT \\
\midrule
L2 & L1 & 42.0 & 49.0 & 52.0 & 64.0 & 54.0 & 59.0 \\
L3 & L1--L2 & 53.0 & 89.0 & 57.0 & 91.0 & 74.0 & 90.0 \\
L4 & L1--L3 & 54.0 & 87.0 & 73.0 & 85.0 & 66.0 & 79.0 \\
\bottomrule
\end{tabular*}
\end{table}

\FloatBarrier
\section{Method}

\label{sec:method}

\begin{figure*}[!t]
\centering
\includegraphics[width=\textwidth]{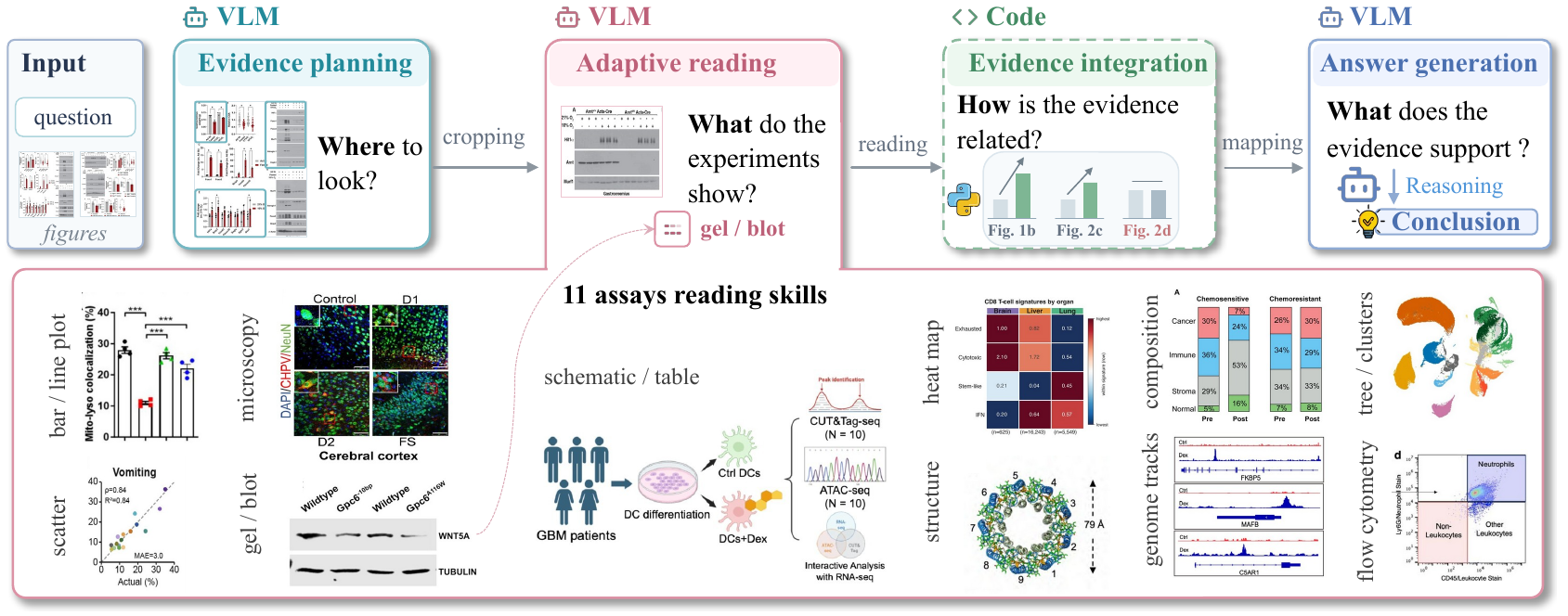}
\caption{\textbf{ARICA workflow.} Evidence planning identifies relevant panels and comparisons, while adaptive reading extracts observations using experiment-specific skills. Code integrates verified evidence across figures, retaining experimental conditions and sources for answer generation. The lower panel shows 11 figure types covered by these skills.}
\label{fig:ARICA}
\end{figure*}

Motivated by the observation-recovery bottleneck, we introduce \textbf{ARICA} (\textbf{A}daptive \textbf{R}eading and \textbf{I}ntegrated \textbf{C}ross-figure \textbf{A}nalysis), a training-free agentic framework that combines experiment-specific reading skills with structured evidence integration to derive conclusions from biological figures. Figure~\ref{fig:ARICA}  shows a four-stage workflow consisting of evidence planning, adaptive reading, programmatic evidence integration, and answer generation. Each model-based stage uses a single model call.

\noindent\textbf{Evidence Planning.}
The planner identifies relevant panels, proposes experimental comparisons and marks regions for closer inspection. It receives the question, original figures and grid-overlaid copies for specifying panel bounding boxes. Guided by the question, the planner reads panel labels, axes, legends and plotted results to infer the experimental comparisons and their provisional directions. Code validates these boxes before cropping the original images, preserving relevant labels, axes and legends. The planner can also request magnified views of small details for subsequent inspection. Each comparison records its source panel, experiment type, intervention, condition, comparator, readout and provisional direction, together with the biological context. These records specify what the reader should verify rather than serving as established evidence.

\noindent\textbf{Adaptive Reading.}
In a separate call, the reader receives original-image crops, full-figure thumbnails and panel-specific instructions, but not the question, to limit answer-driven interpretation. The proposed comparisons are passed to the reader for verification without the planner's provisional directions. The reader applies experiment-specific reading skills: reusable instruction sets covering eleven experiment families. Each skill specifies the visual features, controls and comparisons to inspect for the corresponding experiment type. Using these skills, the reader verifies proposed comparisons and examines individual subplots to identify additional observations. For each comparison, it checks the experimental conditions, measurements and observed changes directly against the images. The skills address group comparisons and trends in quantitative plots, channel-specific signals and morphology in microscopy~\cite{waters2009accuracy}, and lane identities, band changes and loading controls in blots. The reader records observed values or features, effect directions, significance annotations and whether conditions permit comparison, retaining the panel source, visual location and relevant qualifiers.

\noindent\textbf{Cross-Figure Evidence Integration.}
Code integrates the verified comparisons by standardizing factor and readout names and linking comparisons that share these entities across figures. It combines the planner's comparison records with the reader's verified observations before constructing cross-figure links. Each comparison retains its panel source, comparator and experimental context, while drug and genetic perturbations are connected through shared targets. For perturbation experiments, intervention and readout directions determine the relation label. For example, a readout that decreases after factor inhibition yields a positive factor--readout label. Reader-verified directions replace provisional planner labels. Observational comparisons retain their original type, nonsignificant results receive neutral labels, and incomparable measurements and manipulation-efficacy checks are excluded from relational inference.

These links identify candidate relation chains, agreement or conflict between comparisons, context-dependent effects and convergent or opposing perturbations. The resulting relations and comparison records support the final model call, while L3 evaluates the cross-figure links in its answer.

\begin{table}[!t]
\centering\footnotesize
\setlength{\tabcolsep}{2pt}
\renewcommand{\arraystretch}{1.10}
\caption{\textbf{Comparison of inference methods (\%).} Methods are grouped by backbone and evaluated using the same settings.}
\label{tab:agentic_comparison}
\begin{tabular*}{\columnwidth}{@{\extracolsep{\fill}}lrrrrrr@{}}
\toprule
 & \multicolumn{2}{c}{Complete answer} & \multicolumn{4}{c}{Stepwise components} \\
\cmidrule(lr){2-3}\cmidrule(lr){4-7}
Method & Direct & Stepwise & L1 & L2 & L3 & L4 \\
\midrule
\multicolumn{7}{@{}l}{\textit{Gemini 4 Argon}} \\
VLM baseline & 49.37 & 40.57 & 92.24 & 57.76 & \textbf{74.32} & 70.65 \\
ARICA (ours) & \textbf{52.14} & \textbf{44.86} & \textbf{95.81} & \textbf{68.97} & 72.33 & \textbf{73.69} \\
\midrule
\multicolumn{7}{@{}l}{\textit{GPT-6 Astra}} \\
VLM baseline & 40.24 & 26.73 & 85.53 & 47.06 & 57.65 & \textbf{63.31} \\
PyVision~\cite{zhao2025pyvision} & 40.14 & 24.74 & 81.66 & 45.18 & 50.10 & 61.64 \\
Zoom-Refine~\cite{yu2025zoomrefine} & 41.28 & 23.17 & 87.84 & 48.74 & 52.62 & 59.12 \\
ARICA (ours) & \textbf{43.63} & \textbf{30.08} & \textbf{89.62} & \textbf{56.18} & \textbf{61.22} & 59.43 \\
\midrule
\multicolumn{7}{@{}l}{\textit{GPT-5.6 Sol}} \\
VLM baseline & 36.90 & 21.59 & 80.50 & 37.32 & 54.72 & 59.75 \\
PyVision~\cite{zhao2025pyvision} & 37.73 & 20.02 & 85.43 & 36.16 & 49.69 & 58.49 \\
Zoom-Refine~\cite{yu2025zoomrefine} & 36.80 & 23.90 & \textbf{87.63} & 37.63 & 53.35 & 61.53 \\
ARICA (ours) & \textbf{43.32} & \textbf{36.48} & 83.54 & \textbf{58.07} & \textbf{61.95} & \textbf{68.24} \\
\bottomrule
\end{tabular*}
\end{table}

\noindent\textbf{Answer Generation.}
The final model call resumes the planner’s context with integrated evidence, verified comparisons, reader observations, and requested close-up crops. It generates cross-figure links that cite source panels and explain their joint implications (L3), along with a supported conclusion (L4). It can also add evidence or flag interpretations inconsistent with the images. For Stepwise assessment, code appends retained reader observations to L2 and their source panel identifiers to L1, leaving L3, L4, and the explanation unchanged. For Direct assessment, the model reports one key observation per figure as supporting evidence and integrates these observations into a conclusion. In this format, reader observations inform generation but are not appended to the response.

\section{Experiments}

\label{sec:experiments}

\noindent\textbf{Experimental setup.}
We evaluate ARICA and the VLM baseline on all 1,916 Direct assessment tasks and 954 Stepwise assessment tasks using GPT-5.6 Sol, GPT-6 Astra, and Gemini 4 Argon at medium reasoning effort, following the protocol in Section~\ref{sec:protocol}. The baseline generates a complete response from the question and original figures in a single model call. Using GPT-6 Astra and GPT-5.6 Sol, we also compare ARICA with PyVision~\cite{zhao2025pyvision} and Zoom-Refine~\cite{yu2025zoomrefine}. We conduct ablations with GPT-5.6 Sol on the full Stepwise benchmark, removing reading skills, panel reading, or structured evidence. All variants retain three calls by skipping assay classification, replacing panel reading with evidence verification, or omitting the evidence map.

\subsection{Main Results}
\label{sec:arise_evaluation}

\noindent\textbf{Explicit evidence reading improves observation extraction.}
Table~\ref{tab:agentic_comparison} shows that ARICA improves observation extraction (L2) across all three backbones by 9.12--20.75 percentage points over the VLM baseline. These improvements address the difficulty of extracting experimental observations after relevant panels have been identified and accompany higher complete-answer accuracy in both assessment formats. The gains in Direct assessment also show that evidence preparation improves answer quality when reader observations are not appended to the response.

The gains vary across backbones. GPT-5.6 Sol improves observation extraction (L2) and conclusion generation (L4), with complete Stepwise accuracy increasing from 21.59\% to 36.48\%. GPT-6 Astra improves observation extraction and complete-answer accuracy. In the GPT-6 Astra responses we inspected, the model sometimes omits required core claims while adding qualifications or discussing unresolved alternative explanations, contributing to the decline in L4 accuracy. Nevertheless, its complete Stepwise accuracy increases from 26.73\% to 30.08\%, indicating that more answers jointly satisfy the evidence and conclusion requirements.

\noindent\textbf{ARICA outperforms other agentic methods.}
With both GPT-6 Astra and GPT-5.6 Sol, ARICA outperforms PyVision and Zoom-Refine in observation extraction (L2) and complete-answer accuracy in both assessment formats (Table~\ref{tab:agentic_comparison}). PyVision and Zoom-Refine may benefit from broader panel selection, as L1 does not penalize extra panels. ARICA’s higher L2 and complete-answer scores suggest that its advantage lies in reading the experimental comparisons within the selected panels and preserving the resulting observations for conclusion generation. By explicitly extracting and organizing experimental observations, ARICA helps models produce more complete answers that explain what the experiments collectively establish.

\subsection{Ablation Analysis}
\label{sec:ablations}

\begin{table}[!t]
\centering\footnotesize
\setlength{\tabcolsep}{2pt}
\renewcommand{\arraystretch}{1.08}
\caption{\textbf{Component ablations of ARICA (\%).} Results on the full Stepwise benchmark using GPT-5.6 Sol. L1--L4 report component pass rates. All four reports complete-answer accuracy.}
\label{tab:ablations}
\begin{tabular*}{\columnwidth}{@{\extracolsep{\fill}}lrrrrr@{}}
\toprule
Method & L1 & L2 & L3 & L4 & All four \\
\midrule
VLM baseline & 80.50 & 37.32 & 54.72 & 59.75 & 21.59 \\
\midrule
ARICA & 83.54 & \textbf{58.07} & \textbf{61.95} & \textbf{68.24} & \textbf{36.48} \\
\quad w/o reading skills & 83.12 & 54.82 & 59.12 & 63.42 & 31.13 \\
\quad w/o panel reading & 82.49 & 39.10 & 59.43 & 63.84 & 24.74 \\
\quad w/o structured evidence & \textbf{85.12} & 52.10 & 58.70 & 61.53 & 29.66 \\
\bottomrule
\end{tabular*}
\end{table}

Table~\ref{tab:ablations} shows removing panel reading lowers complete-answer accuracy from 36.48\% to 24.74\%, with L2 declining most and only a 1.05-point change in L1. Because this stage combines subplot inspection with retention of extracted observations, the result supports acquiring and preserving evidence beyond panel selection. Reading skills and structured evidence also contribute to observation extraction and conclusion generation. Without reading skills, L2 falls from 58.07\% to 54.82\% and complete-answer accuracy falls to 31.13\%. Removing structured evidence reduces accuracy to 29.66\% and lowers L2--L4 despite higher L1. These results highlight the importance of recovering experimental observations and preserving their conditions, controls, and sources for subsequent cross-figure integration and conclusion generation.

\section{Conclusion}
\label{sec:conclusion}

BioThread evaluates the capabilities VLMs need to help researchers synthesize published biomedical evidence. Its paired Direct and Stepwise assessments evaluate supporting evidence, core-claim coverage, and claim strength. Across 11 VLMs, identifying relevant panels does not guarantee complete observation extraction, and conclusions can cover all required core claims while overstating the evidence. We introduce ARICA, which combines experiment-specific reading with structured evidence integration and improves complete-answer accuracy across three backbones. These results highlight the value of explicit evidence interpretation. Future work should build on these findings to develop scientific reading assistants that synthesize experimental evidence into well-supported, appropriately qualified conclusions.

\section*{LLM Usage Statement}
GPT-5.6 Sol assisted question and ground-truth answer construction and the annotation audits described in Section~\ref{sec:construction}. DeepSeek-V4-Pro provided automated scientific-content grading; GPT-5.6 Sol, Qwen3.8-Flash and Gemini 3.8 Flash were used in the cross-evaluator analysis. The models and inference methods listed in Tables~\ref{tab:baseline} and~\ref{tab:agentic_comparison} were used as experimental systems. ChatGPT was used to assist with manuscript polishing. The authors retain responsibility for the scientific claims, reported results and final manuscript.

{\small
\bibliographystyle{ieeenat_fullname}
\bibliography{main,supplementary_sources}
}

\clearpage
\addtocontents{toc}{\protect\setcounter{tocdepth}{2}}
\setlength{\textfloatsep}{8pt plus 2pt minus 2pt}
\setlength{\dbltextfloatsep}{8pt plus 2pt minus 2pt}
\setlength{\floatsep}{10pt plus 2pt minus 2pt}
\setlength{\dblfloatsep}{8pt plus 2pt minus 2pt}
\setlength{\intextsep}{8pt plus 2pt minus 2pt}
\captionsetup[table]{font=small,skip=5pt}
\captionsetup[figure]{font=small,skip=5pt}
\setlength{\emergencystretch}{1em}
\hyphenation{ARICA}

\counterwithin{table}{section}
\counterwithin{figure}{section}
\renewcommand{\thetable}{\thesection\arabic{table}}
\renewcommand{\thefigure}{\thesection\arabic{figure}}
\renewcommand{\theHtable}{\thesection.\arabic{table}}
\renewcommand{\theHfigure}{\thesection.\arabic{figure}}
\setcounter{topnumber}{3}
\setcounter{bottomnumber}{2}
\setcounter{totalnumber}{5}
\renewcommand{\topfraction}{0.90}
\renewcommand{\bottomfraction}{0.80}
\renewcommand{\textfraction}{0.08}
\renewcommand{\floatpagefraction}{0.75}
\renewcommand{\dbltopfraction}{0.90}
\renewcommand{\dblfloatpagefraction}{0.75}
\makeatletter
\setlength{\@fptop}{0pt}
\setlength{\@fpsep}{18pt}
\setlength{\@fpbot}{0pt plus 1fil}
\setlength{\@dblfptop}{0pt}
\setlength{\@dblfpsep}{18pt}
\setlength{\@dblfpbot}{0pt plus 1fil}
\makeatother
\let\originalsubsection\subsection
\renewcommand{\subsection}{\Needspace{6\baselineskip}\originalsubsection}

\newcommand{\suppTableStyle}{%
  \fontsize{8.5}{10.2}\selectfont
  \renewcommand{\arraystretch}{1.08}%
  \setlength{\tabcolsep}{3pt}%
  \setlength{\heavyrulewidth}{0.6pt}%
  \setlength{\lightrulewidth}{0.3pt}%
  \setlength{\cmidrulewidth}{0.25pt}%
  \arrayrulecolor{black!55}%
}
\newcommand{\suppWideTableStyle}{%
  \suppTableStyle
  \fontsize{9}{10.8}\selectfont
  \setlength{\tabcolsep}{5pt}%
}
\newcommand{\suppTableHead}[1]{\textbf{#1}}
\newcommand{\suppTableGroup}[2]{%
  \rowcolor{black!4}%
  \multicolumn{#1}{@{}l}{\strut\textbf{#2}}\\
}

\raggedbottom
\clubpenalty=10000
\widowpenalty=10000
\displaywidowpenalty=10000
\appendix

\onecolumn
\noindent\begin{minipage}{\textwidth}
\begin{center}
{\Large\bfseries \thetitle\par}
\vspace{0.4em}
{\large Supplementary Material\par}
\end{center}
\vspace{0.6em}
This supplementary material provides details of dataset construction and evaluation, additional benchmark diagnostics and ARICA experiments, dataset examples, and the complete prompts and tool definitions.
\par\vspace{0.5em}
\begingroup
\setcounter{tocdepth}{2}
\hypersetup{linkcolor=black}
\tableofcontents
\endgroup
\end{minipage}
\clearpage
\twocolumn

\section{Dataset Construction and Review}
\label{app:dataset_details}

This appendix describes candidate filtering, ground-truth answer construction, and scientific review. The final benchmark contains 1,916 Direct tasks and 954 paired Stepwise tasks.

\subsection{Question Generation and Filtering}
\label{app:dataset_curation}

BioThread was curated through successive checks of question quality, annotation consistency, and visual evidence support. Two rounds of question generation using GPT-5.6 Sol produced 4,375 and 2,146 candidates, yielding an initial pool of 6,521. Text-based checks assessed question clarity, consistency with the source paper, and redundancy. Questions were narrowed once when necessary, and duplicate or overlapping scientific targets within each paper were removed, leaving 4,405 candidates. Ground-truth answers were then constructed and checked against the corresponding Results passages and figure captions, retaining 3,893 Direct candidates.

Stepwise annotations were derived from these 3,893 candidates. Cross-figure link validation retained 2,062 candidates, and subsequent checks of panel identifiers, caption consistency, and experimental observations retained 1,247. Both formats then underwent visual evidence verification to assess whether the required observations and conclusions were supported by the supplied figures without depending on information available only in the manuscript text. This stage retained 2,474 Direct and 1,106 Stepwise candidates for final scientific review (Appendix~\ref{app:scientific_review}). Table~\ref{tab:dataset_curation} summarizes the filtering process. Details of ground-truth answer construction and support checks appear in Appendix~\ref{app:reference_construction}.

\begin{table}[!htbp]
\centering\suppTableStyle
\caption{\textbf{Candidate generation and filtering.} Counts show candidates generated in each round and retained after each stage. Parentheses indicate removals at that stage. Stepwise annotation begins with the 3,893 Direct candidates retained after ground-truth answer validation. A dash denotes an inapplicable stage.}
\label{tab:dataset_curation}
\begin{tabularx}{\columnwidth}{@{}Xrr@{}}
\toprule
\suppTableHead{Stage} & \suppTableHead{Direct} & \suppTableHead{Stepwise} \\
\midrule
Candidate generation (round 1) & 4,375 & --- \\
Candidate generation (round 2) & 2,146 & --- \\
Combined candidates & 6,521 & --- \\
\midrule
Text validation and deduplication & 4,405 ($-2{,}116$) & --- \\
Ground-truth answer validation & 3,893 ($-512$) & --- \\
Cross-figure link validation & --- & 2,062 ($-1{,}831$) \\
Panel and observation validation & --- & 1,247 ($-815$) \\
Visual evidence verification & 2,474 ($-1{,}419$) & 1,106 ($-141$) \\
\midrule
\textbf{Final scientific review} & 1,916 ($-558$) & 954 ($-152$) \\
\bottomrule
\end{tabularx}
\end{table}

\FloatBarrier

\subsection{Ground-Truth Answer Construction}
\label{app:reference_construction}

\paragraph{Scientific targets.}
Scientific conclusions stated in the source papers are extracted using sentence identifiers and grouped by finding, subject, and condition. Each target contains two to four independently checkable judgments supported by at least two core figures. Scientific targets retain the background stated in the question and a minimal reference answer, in addition to the independently checkable judgments described in Sec.~3.2 of the main paper. Each judgment concerns one subject, condition, and relation, preserves the generality of the authors' finding, and is linked to a Results sentence citing a main figure. Every core figure must contribute necessary answer content: removing any one would remove part of the required answer. Questions cite figures by number and must not disclose or suggest the expected observations or conclusion. Previously constructed targets from the same paper are supplied during generation to avoid rebuilding the same point.

During construction, questions may be narrowed and failed ground-truth answers revised once before exclusion, while within-paper comparisons consolidate equivalent or nested targets.

\paragraph{Direct answers.}
For Direct ground-truth answers, each evidence item states an observation rather than an interpretation and identifies the decisive comparison, condition, and direction in its source figure. The conclusion must require every item and go beyond any single observation. Audits check source support, evidence necessity, claim strength, question clarity, and answer leakage.

Ground-truth conclusions preserve the substantive findings, their supported strength, and their experimental scope. We simplify redundant wording using fixed-pattern edits while retaining expressions of scientific uncertainty, including ``may,'' ``might,'' and ``suggests,'' together with qualifiers that affect the interpretation of a claim. Edits that introduce a new claim are rejected. Each evidence item preserves the principal comparison, experimental condition, and direction of change. This produces concise reference answers that capture the essential scientific findings without requiring incidental experimental details.

\paragraph{Structured conclusions.}
Each ground-truth conclusion is represented by up to three independent core claims, the strongest claim type, and verbatim source excerpts supporting that classification. Core claims retain the scientific subject, substantive outcome, direction, essential comparisons, and qualifiers that determine the finding's meaning and certainty. The subject is retained as stated, including when it is a method, model, tool, dataset, or resource. Observed absences of change and logically important qualifiers such as ``partly'' or ``required for full expansion'' are preserved. Incidental quantities, doses, durations, procedural details, illustrative examples, and supporting reasons are excluded from the required content. Examples introduced by ``including,'' ``for example,'' or ``such as'' are retained only when they constitute a central comparison. The extraction adds no claim and preserves the conclusion's uncertainty wording.

A single GPT-5.6 Sol call at medium reasoning effort derives this structured representation from the source conclusion without further audit or editing at the automated extraction stage. It is subsequently examined during scientific review for consistency with the supplied figures, including whether the represented core claims and assigned claim type are supported by the experimental evidence (Appendix~\ref{app:scientific_review}).

The grading protocol orders the categories as association, causality within the tested system, mechanism, and explicit generalization beyond that system. Association includes correlations, descriptive comparisons and predictive or performance results. Causality concerns a factor or intervention affecting, requiring, driving, preventing or rescuing an outcome within the studied system without specifying an explanatory pathway. Mechanism describes how an effect arises through a pathway, mediator, molecular step or process; a proposed mechanism remains in this category with its uncertainty preserved in the core claim. Generalization requires an explicit extension beyond the studied systems or a universality claim. A generic plural subject, present tense or an unhedged sentence does not by itself constitute generalization. Classification follows the claims actually made rather than individual trigger words.

\paragraph{Stepwise answers.}
Stepwise ground-truth answers reuse the Direct question stem, figures and ground-truth conclusion. Cross-figure links connect observations from panels in different figures and state their joint implications in terms of what was measured. Audits check that each side is supported by its Results sentence and caption, that the link needs both observations without adding implications beyond the source text, and that the links collectively support rather than repeat the conclusion. Every Results sentence used must identify panel letters, and every cited panel must have a corresponding caption description. All panels named within the relevant citation are required. Each panel observation is constructed only from that panel's caption and citing sentence. A failed observation is revised once; repeated audit failure, unstated panel content or disagreement between panel letters in text and caption causes exclusion.

\paragraph{Text-based support verification.}
The construction stage concludes with a text-based support audit. For each conclusion claim and each point in an evidence item, panel observation or cross-figure link, it records whether support comes from a supplied panel, another figure, paper text alone or an unclear source. A point unsupported by the supplied figures is removed only when the conclusion does not require it. A second call rewrites the affected item using its original wording; the rewrite is applied only if it is shorter, adds no content words and preserves the meaning of retained points. Otherwise the original item is kept and flagged. Unclear points and definitions are retained, and text-only conclusion claims are flagged without alteration. At the final data check, tasks whose required answers depend on information available only in the manuscript text, but absent from the supplied question and figures, are excluded from the benchmark.

\paragraph{Supplementary figures.}
Necessary supplementary or extended-data figures are added only when their original images and complete captions are available; otherwise the target is excluded. Added figures are numbered after the paper's last main figure, and their ground-truth answers are constructed from Results text and captions. During annotation construction, images are inspected only to locate panels in these added figures; other automated construction of ground-truth answers and support audits use text and captions. Main figures no longer contributing necessary answer content are removed, and every edit retains its original text. Questions are not selected by testing whether they can be answered without figures. The resulting candidates then undergo visual evidence verification (Appendix~\ref{app:dataset_curation}) and final scientific review (Appendix~\ref{app:scientific_review}).

\subsection{Scientific Review}
\label{app:scientific_review}

Five researchers participated in the final scientific review of 2,474 Direct and 1,106 Stepwise candidates. Three reviewers focused on question quality and experimental evidence, while two examined the scientific conclusions. The review assessed the correspondence among questions, supplied figures, ground-truth observations, cross-figure relations, and conclusions.

Reviewers examined whether the required findings could be established from the supplied question and figures, with particular attention to experimental conditions, comparison groups, directions of change, and the interpretation of the results. Questions were also checked for scientific clarity, dependence on multiple figures, and the absence of wording that revealed the expected findings. For Stepwise tasks, the review additionally covered panel references and the scientific relationships expressed by cross-figure links. Conclusion review considered the conclusion wording, extracted core claims, and whether the assigned claim type reflected the strength and scope of the supporting evidence. Claim-type inconsistencies were corrected when the underlying conclusion remained supported. Tasks were excluded if the conclusion itself exceeded the visual evidence or the inconsistency could not be resolved. Scientific targets were retained only when their required findings were adequately grounded in the provided figures.

Unclear wording and correctable annotation inconsistencies could be flagged for revision. Retention of a Stepwise task additionally required retention of its corresponding Direct task. The review retained 1,916 of 2,474 Direct candidates (77.4\%) and 954 of 1,106 Stepwise candidates (86.3\%), corresponding to 1,916 distinct scientific targets and 2,870 assessment tasks. Table~\ref{tab:review_exclusions} summarizes the exclusion decisions and their primary scientific reasons. Each excluded candidate is assigned one primary reason, with category counts summing to the 558 Direct and 152 Stepwise exclusions. Stepwise exclusions caused by rejection of the paired Direct task are recorded separately from annotation-specific failures.

\begin{table}[!htbp]
\centering\suppTableStyle
\caption{\textbf{Reasons for exclusion during scientific review.} Each excluded candidate is assigned one primary reason. The final category records Stepwise exclusions caused by rejection of the corresponding Direct task.}
\label{tab:review_exclusions}
\begin{tabularx}{\columnwidth}{@{}Xrr@{}}
\toprule
\suppTableHead{Primary exclusion reason} & \suppTableHead{Direct} & \suppTableHead{Stepwise} \\
\midrule
Insufficient visual support & 220 & 15 \\
Incorrect or ambiguous observations & 118 & 38 \\
Invalid cross-figure integration & 82 & 27 \\
Unsupported conclusions & 100 & 12 \\
Ambiguous scientific questions & 38 & 0 \\
Corresponding Direct task excluded & --- & 60 \\
\midrule
\textbf{Total excluded} & 558 & 152 \\
\bottomrule
\end{tabularx}
\end{table}

To assess review consistency, two reviewers independently evaluated a stratified subset of 200 candidates, including 100 Direct and 100 Stepwise tasks. Initial decisions were recorded before discussion. The reviewers agreed on retaining 127 candidates and excluding 47, yielding exact agreement on 87.0\% of inclusion decisions (Table~\ref{tab:review_consistency}).

\begin{table}[!htbp]
\centering\suppTableStyle
\caption{\textbf{Reviewer agreement on candidate inclusion.} Two reviewers independently assessed 200 candidates, comprising 100 Direct and 100 Stepwise tasks. Counts and exact agreement reflect their initial binary inclusion decisions before discussion.}
\label{tab:review_consistency}
\begin{tabularx}{\columnwidth}{@{}Xr@{}}
\toprule
\suppTableHead{Statistic} & \suppTableHead{Result} \\
\midrule
Independently reviewed candidates & 200 \\
Direct / Stepwise & 100 / 100 \\
Agreement on retention & 127 \\
Agreement on exclusion & 47 \\
Disagreements & 26 \\
\midrule
\textbf{Exact agreement} & 87.0\% \\
\bottomrule
\end{tabularx}
\end{table}

Together with the figure-level support checks, this review establishes a consistent scientific basis for the questions, supporting evidence, and conclusions retained in BioThread.

\FloatBarrier

\Needspace{8\baselineskip}
\section{Evaluation Protocol}
\label{app:evaluation_protocol}
\label{app:construction_evaluation}

Evaluated models receive only the question and figure images, without captions or paper text. Model-based grading uses text-only inputs containing the response and the ground-truth material relevant to each component. For cross-figure integration, captions of candidate substitute panels are supplied to assess whether they provide equivalent experimental evidence. Additional statements flagged in Direct responses are checked against the source paper's numbered text. Evidence content and conclusions are evaluated separately, allowing an answer to receive credit for valid observations while its concluding statement is assessed against the required core claims and supported claim strength.

\subsection{Direct Evidence Grading}
\label{app:direct_grading}

The evidence grader receives the question, its stated background, the required figure-level evidence, and the model's answer. Evidence grading focuses on the scientific content of each required observation. A result is credited when the answer identifies the relevant experimental comparison and its direction, allowing equivalent wording and omitting requirements for exact numerical values or secondary details. The grader assigns one of four labels to each ground-truth evidence item. These item-level labels are distinct from the overall Direct-answer labels in Appendix~\ref{app:score_aggregation}.

\noindent\textbf{Present.} The answer states the figure's main comparison and its direction. Equivalent wording is accepted; exact values, exhaustive lists and secondary qualifiers are not required. The answer must report the required experimental observation; it need not reproduce the ground-truth wording.

\noindent\textbf{Overstated.} The answer turns the ground-truth observation into a stronger proposition. The supplied rubric gives five examples: a reduction described as abolition, ``most'' changed to ``all,'' a contribution described as necessary, an association described as an effect, and a result in one tested system stated as general. Intensifying adjectives alone do not establish overstatement; the asserted proposition must become stronger.

\noindent\textbf{Missing.} The answer does not state the required experimental observation. Related background or discussion does not itself report the required observation.

\noindent\textbf{Contradicted.} The answer states an observation incompatible with the ground-truth evidence. This differs from failing to report the observation and is handled as contradiction in the answer-level scoring rule.

Additional observations are assessed separately, so valid scientific details beyond the minimal reference answer do not reduce the score. The grader identifies statements outside the requested observations. Statements flagged as potentially unsupported are checked in a second call against the source paper's numbered text, without external knowledge, and labeled supported, contradicted, or not addressed. Only contradictions established by that text affect the answer-level verdict; lack of coverage in the text is not treated as contradiction. This procedure evaluates the required findings while accommodating scientifically equivalent descriptions.

At the answer level, an overstated evidence item can yield an overstatement label even when the conclusion passes. The Direct conclusion is graded separately using the same protocol as Stepwise L4 (Appendix~\ref{app:conclusion_grading}). This distinction preserves separate checks on the experimental observations reported and the interpretation assigned to them.

\subsection{Stepwise Evidence Grading}
\label{app:stepwise_grading}

Stepwise grading evaluates complementary aspects of experimental interpretation. L1 measures coverage of the required source panels, with panel-selection precision, recall, and F1 providing additional localization diagnostics. L2 evaluates the experimental observations associated with those panels, requiring the correct comparison, measured outcome, and direction of change. L3 evaluates whether observations from different figures are combined into the required scientific implication. For L3, equivalent panels are accepted when their captions establish the same measurement or assay and experimental comparison.

Panel localization (L1) is scored programmatically. Every required panel must appear among those listed or read in the answer. Panel ranges and lists are expanded, additional panels are allowed, and a required whole figure counts as listed when the answer names that figure or any of its panels.

Observation extraction (L2) and cross-figure integration (L3) are assessed in one text-only grading call using content rather than wording. An L2 ground-truth observation is present only when the answer states the same comparison between the same groups in the same direction, from the same named visual element. The observation may appear anywhere in the response, but every comparison contained in the ground-truth observation must be expressed. Other statuses distinguish vague readings, where the visual location is never specified; wrong readings from a different subplot, panel or measure; contradicted observations; and missing observations.

Before L3 grading, code routes each ground-truth cross-figure link to candidate answer links. A link connecting a required panel from each side is judged against the required panels. If no such link exists, links connecting the same two figures through other panels are considered with the captions of all panels involved. If neither route yields a candidate, the required link fails without a grading call. A substituted pair is admissible only if every substituted panel supplies the same kind of evidence: the same measurement or assay on the same comparison.

A ground-truth L3 link is present only when a routed answer link states the required joint implication. Inadmissible substitute panels are labeled wrong pair; an implication that differs, does not follow or reverses direction is a wrong inference; absence of the required implication is missing. Missing implications are not inferred from unrouted links or from the final conclusion. L2 passes only when all ground-truth observations are present, and L3 only when all required links are present.

This component-level protocol distinguishes identifying relevant visual evidence, accurately reporting experimental findings, and integrating those findings into a scientific explanation.

\subsection{Conclusion Grading}
\label{app:conclusion_grading}

Direct conclusions and Stepwise L4 are evaluated using the same structured conclusion key and verdict rules. Paired tasks share the ground-truth core claims and claim type. The grader identifies the overall concluding statement, which may contain multiple sentences, and verifies its quoted text verbatim against the submitted answer. Supporting observations and intermediate reasoning are scored separately, ensuring that conclusion evaluation reflects what the model explicitly concludes.

Core-claim coverage assesses whether the conclusion expresses each required scientific finding, including the subject, substantive outcome, direction, and essential comparisons. The rubric accepts equivalent terminology, faithful paraphrases, and more cautious formulations that preserve the required content. Only the substantive findings encoded in the core claims are required. A claim is missing when a substantive element is absent and contradicted when the conclusion asserts an incompatible outcome. Context labels such as a cell-line name may be omitted, but a specific process or direction cannot be replaced with a broader topic. A disjunction is accepted only when both alternatives preserve the required content.

Claim strength is evaluated independently of content coverage. The grader classifies the strongest scientific claim expressed in the conclusion and checks whether tentative findings are presented with an appropriate degree of certainty. The rubric distinguishes descriptive or associative findings, causal effects within tested systems, mechanistic explanations, and explicit generalizations beyond those systems. Overstatement occurs when the answer uses a stronger claim type than the ground-truth conclusion or presents a tentative core claim as established. More cautious wording is accepted when it preserves the required substantive content.

In both formats, a conclusion passes only when all required core claims are present, without contradiction or overstatement. Core-claim coverage and claim strength are assessed separately, enabling the analysis of conclusion completeness and whether the interpretation exceeds the supporting evidence. This separation enables BioThread to evaluate both the completeness of scientific conclusions and the strength of the interpretations they express.

\begin{table*}[!t]
\centering\suppWideTableStyle
\caption{\textbf{Cross-evaluator agreement.} Entries report exact agreement (\%) with DeepSeek-V4-Pro on the same 100 Direct and 100 Stepwise responses. $n$ denotes the number of binary verdicts. L1 is scored programmatically.}
\label{tab:evaluator_agreement}
\begin{tabular*}{\textwidth}{@{\extracolsep{\fill}}lrrrr@{}}
\toprule
\suppTableHead{Verdict unit} & \suppTableHead{$n$} & \suppTableHead{GPT-5.6 Sol} & \suppTableHead{Qwen3.8-Flash} & \suppTableHead{Gemini 3.8 Flash} \\
\midrule
\suppTableGroup{5}{Direct: 100 answers}
\textbf{Complete answer} & 100 & 94.0 & 96.0 & 99.0 \\
Conclusion & 100 & 96.0 & 97.0 & 97.0 \\
Evidence item & 223 & 95.1 & 96.4 & 96.9 \\
\midrule
\suppTableGroup{5}{Stepwise: 100 answers}
\textbf{Complete answer (all L1--L4)} & 100 & 92.0 & 93.0 & 93.0 \\
L1: Panel localization & 100 & 100.0 & 100.0 & 100.0 \\
L2: Observation extraction & 100 & 89.0 & 92.0 & 88.0 \\
L3: Cross-figure integration & 100 & 94.0 & 92.0 & 92.0 \\
L4: Conclusion generation & 100 & 87.0 & 87.0 & 93.0 \\
Observation item & 277 & 90.6 & 94.2 & 93.1 \\
Cross-figure link & 118 & 94.9 & 93.2 & 93.2 \\
\bottomrule
\end{tabular*}
\end{table*}

\begin{table*}[!t]
\centering\suppWideTableStyle
\caption{\textbf{Response scores across evaluators.} All evaluators score the same 100 Direct and 100 Stepwise responses. Answer-level entries count passes out of 100. Item-level entries report required items judged present / total.}
\label{tab:evaluator_scores}
\begin{tabular*}{\textwidth}{@{\extracolsep{\fill}}lrrrr@{}}
\toprule
\suppTableHead{Scored criterion} & \suppTableHead{DeepSeek-V4-Pro} & \suppTableHead{GPT-5.6 Sol} & \suppTableHead{Qwen3.8-Flash} & \suppTableHead{Gemini 3.8 Flash} \\
\midrule
\suppTableGroup{5}{Direct: 100 answers}
\textbf{Complete answer} & 60 & 54 & 62 & 61 \\
Conclusion & 67 & 69 & 70 & 70 \\
Evidence items & 197/223 & 188/223 & 201/223 & 198/223 \\
\midrule
\suppTableGroup{5}{Stepwise: 100 answers}
\textbf{Complete answer (all L1--L4)} & 46 & 40 & 51 & 49 \\
L1: Panel localization & 92 & 92 & 92 & 92 \\
L2: Observation extraction & 60 & 55 & 66 & 66 \\
L3: Cross-figure integration & 76 & 74 & 84 & 80 \\
L4: Conclusion generation & 72 & 65 & 79 & 71 \\
Observation items & 223/277 & 209/277 & 237/277 & 230/277 \\
Cross-figure links & 93/118 & 91/118 & 101/118 & 97/118 \\
\bottomrule
\end{tabular*}
\end{table*}

\subsection{Score Aggregation}
\label{app:score_aggregation}

A Direct answer is first labeled contradictory if a required evidence item or conclusion is contradicted, or if the paper contradicts a flagged additional statement. Otherwise, it is labeled overstatement if an evidence item or conclusion is overstated. If neither condition applies, the answer is fully correct when every evidence item and the conclusion are present, partial when any required content is present, and no required content otherwise. Complete-answer accuracy is the proportion of fully correct responses. Conclusion accuracy is the proportion of conclusions graded present.

For Stepwise, L1 passes when all ground-truth panels are listed or read, L2 when all required observations are present, L3 when all required links are present, and L4 when the conclusion is present. Complete-answer accuracy requires all four to pass on the same response. Item-level coverage reports the fraction of required figure-level evidence items, panel-level observations or cross-figure links correctly reported, so identifying some items can coexist with failure of a component or the complete answer.

All grading calls are text-only. An unusable reply is requested once more with the same messages. A conclusion grade is accepted only when its quotations occur in the answer, every core claim is assessed, and the overall verdict is consistent with the grading protocol. If the retry remains unusable, the conclusion is left ungraded. This procedural outcome is distinct from a missing, contradicted, or overstatement label.

Verbatim prompts and scoring code accompany the dataset. Appendix~\ref{app:evaluator_validation} reports the existing cross-evaluator validation on the same 100 Direct and 100 Stepwise responses. The details here specify the grading procedure and introduce no additional evaluation results.

\subsection{Cross-Evaluator Agreement}
\label{app:evaluator_validation}

We examine the reproducibility of the evaluation protocol using three additional graders, GPT-5.6 Sol, Qwen3.8-Flash, and Gemini 3.8 Flash, on a fixed set of 100 Direct and 100 Stepwise responses randomly sampled within each assessment format. All evaluators receive identical answers and ground-truth requirements, allowing their verdicts to be compared at both the answer and evidence-item levels. DeepSeek-V4-Pro, used in the main experiments, serves as the comparison evaluator.

\noindent\textbf{Verdict units and agreement.}
Answer-level verdicts assess a complete answer or one component; item-level verdicts assess each required figure-level evidence item, panel-level observation, or cross-figure link. Exact agreement is the fraction of matching pass/fail labels, including shared failures. L1 is scored programmatically and therefore has identical labels across evaluators.

As shown in Table~\ref{tab:evaluator_agreement}, complete-answer agreement with DeepSeek-V4-Pro reaches 94.0--99.0\% for Direct assessment and 92.0--93.0\% for Stepwise assessment. Agreement also remains high for individual evidence judgments, including Direct evidence items, Stepwise observations, and cross-figure links. These results show that the principal evaluation decisions are consistently reproduced across different evaluator models on the same responses.

Table~\ref{tab:evaluator_scores} further reports the scores assigned by each evaluator, providing a complementary view of how the shared grading criteria are applied across answer components. Together, these analyses support the reproducibility of the component-level evaluation protocol and its complete-answer judgments.

\subsection{Human--Evaluator Agreement}
\label{sec:human_evaluator_agreement}

We assess agreement with expert scientific judgments using the same randomly sampled set of 100 Direct and 100 Stepwise responses as the cross-evaluator analysis in Appendix~\ref{app:evaluator_validation}. This audit compares human and automated decisions on fixed model responses under the same grading criteria.

\paragraph{Human audit.}
Two researchers with biomedical research experience independently assess each response using the criteria in Appendices~\ref{app:direct_grading}--\ref{app:conclusion_grading}. Reviewers receive the question, supplied figures, ground-truth annotations, and model response, without access to the generating model's identity or the automated verdicts. The relevant source-paper passages and panel captions are also provided when verifying additional statements in Direct responses and assessing alternative panels in Stepwise cross-figure integration, respectively.

Direct assessment covers the required experimental observations and the scientific conclusion. Stepwise assessment covers panel-level observations, cross-figure relationships, and the conclusion. Both formats use the same conclusion criteria, with core-claim coverage and claim strength assessed separately. Initial judgments are recorded before discussion, after which disagreements are resolved to establish the final human judgments.

\paragraph{Agreement with expert judgments.}
Table~\ref{tab:human_agreement} reports exact agreement, defined as the proportion of matching binary verdicts, including shared failures. Human--human agreement uses the independent judgments before discussion; evaluator--human agreement compares DeepSeek-V4-Pro with the final human judgments. Core-claim coverage is an answer-level judgment of whether all required claims are present without contradiction. Claim-strength agreement concerns the binary overstatement verdict, including whether tentative findings are presented as established.

Complete-answer agreement between the two reviewers is 91.0\% for Direct and 88.0\% for Stepwise assessment. DeepSeek-V4-Pro agrees with the final human judgments on 92.0\% and 90.0\% of complete-answer decisions, respectively. Its agreement with the final human conclusion verdicts is 93.0\% for Direct and 92.0\% for Stepwise assessment. These comparisons assess consistency in judging both the evidence required for a complete answer and the conclusion explicitly stated by the model.

\paragraph{Evaluation scores.}
Table~\ref{tab:human_scores} compares the scores obtained from the final human judgments and DeepSeek-V4-Pro. Complete-answer scores follow the aggregation rules in Appendix~\ref{app:score_aggregation}; Stepwise scores incorporate the same programmatic L1 verdict in both evaluations. Human evaluation yields 58 complete Direct answers and 44 complete Stepwise answers, compared with 60 and 46 under DeepSeek-V4-Pro. Automated complete-answer accuracy is therefore higher by a net two percentage points in each format. Conclusion scores are also close: 66 versus 67 for Direct and 70 versus 72 for Stepwise assessment. Together, the agreement rates and score comparisons characterize the correspondence between automated evaluation and expert judgments on the audited responses.

\begin{table}[!htbp]
\centering\suppTableStyle
\caption{\textbf{Human--evaluator agreement.} Exact agreement on the same 100 Direct and 100 Stepwise responses. Human--human agreement uses initial judgments before discussion; evaluator--human agreement compares DeepSeek-V4-Pro with the final human judgments. $n$ is the number of binary judgments.}
\label{tab:human_agreement}
\begin{tabularx}{\columnwidth}{@{}Xrrr@{}}
\toprule
\suppTableHead{Verdict unit} & \suppTableHead{$n$} & \suppTableHead{\shortstack{Human--\\human (\%)}} & \suppTableHead{\shortstack{Evaluator--\\human (\%)}} \\
\midrule
\suppTableGroup{4}{Direct: 100 answers}
\textbf{Complete answer} & 100 & 91.0 & 92.0 \\
Conclusion & 100 & 92.0 & 93.0 \\
Core-claim coverage & 100 & 90.0 & 92.0 \\
Claim strength & 100 & 94.0 & 95.0 \\
Evidence item & 223 & 86.5 & 89.2 \\
\midrule
\suppTableGroup{4}{Stepwise: 100 answers}
\textbf{Complete answer (all L1--L4)} & 100 & 88.0 & 90.0 \\
L2: Observation extraction & 100 & 86.0 & 88.0 \\
L3: Cross-figure integration & 100 & 88.0 & 91.0 \\
L4: Conclusion generation & 100 & 89.0 & 92.0 \\
Core-claim coverage & 100 & 89.0 & 91.0 \\
Claim strength & 100 & 93.0 & 94.0 \\
Observation item & 277 & 87.0 & 89.2 \\
Cross-figure link & 118 & 86.4 & 89.8 \\
\bottomrule
\end{tabularx}
\end{table}

\begin{table}[!htbp]
\centering\suppTableStyle
\caption{\textbf{Human and automated evaluation scores.} Answer-level entries count passes out of 100; item-level entries report required items judged present / total. Automated scores are from DeepSeek-V4-Pro on the same responses as Table~\ref{tab:evaluator_scores}. L1 is scored programmatically and shared by both columns. Human scores use the final judgments after discussion.}
\label{tab:human_scores}
\begin{tabularx}{\columnwidth}{@{}Xrr@{}}
\toprule
\suppTableHead{Scored criterion} & \suppTableHead{Human} & \suppTableHead{\shortstack{DeepSeek-\\V4-Pro}} \\
\midrule
\suppTableGroup{3}{Direct: 100 answers}
\textbf{Complete answer} & 58 & 60 \\
Conclusion & 66 & 67 \\
Evidence items & 191/223 & 197/223 \\
\midrule
\suppTableGroup{3}{Stepwise: 100 answers}
\textbf{Complete answer (all L1--L4)} & 44 & 46 \\
L1: Panel localization & 92 & 92 \\
L2: Observation extraction & 58 & 60 \\
L3: Cross-figure integration & 73 & 76 \\
L4: Conclusion generation & 70 & 72 \\
Observation items & 219/277 & 223/277 \\
Cross-figure links & 91/118 & 93/118 \\
\bottomrule
\end{tabularx}
\end{table}

\FloatBarrier

\Needspace{8\baselineskip}
\section{Benchmark Diagnostics}
\label{app:diagnostic_results}

The following analyses examine dependence on visual evidence, the relationship between evidence completeness and conclusion accuracy, and model behavior when evidence or intermediate answers are changed. Each experiment states its own evaluation set and denominator.

\subsection{Dependence on Visual Evidence}
\label{app:visual_controls}

BioThread derives questions from scientific findings in source articles and verifies their support across multiple experimental figures during dataset construction. To assess whether the resulting tasks depend on the associated visual evidence, we evaluate GPT-5.6 Sol under three input conditions: correct figures, question only, and mismatched figures. The last condition preserves the expected figure identifiers while replacing the corresponding images with unrelated figures. All conditions use the Stepwise assessment format, a single model call at medium reasoning effort, and an output limit of 16,000 tokens. We conduct the experiment on 200 questions and evaluate all responses using DeepSeek-V4-Pro, retaining 198 questions with valid grades across all three conditions.

\begin{table}[!htbp]
\centering\suppTableStyle
\setlength{\tabcolsep}{2pt}
\caption{\textbf{Visual evidence controls.} Results on 198 Stepwise questions using GPT-5.6 Sol. All three conditions use single-call baseline inference. Component accuracies (L1--L4), complete-answer accuracy, and overstatement rates use all 198 responses (\%). Panel metrics and observation coverage are per-question means (\%).}
\label{tab:visual_controls}
\begin{tabular*}{\columnwidth}{@{\extracolsep{\fill}}lrrr@{}}
\toprule
\suppTableHead{Metric} & \suppTableHead{\shortstack[r]{Correct\\figures}} & \suppTableHead{\shortstack[r]{Question\\only}} & \suppTableHead{\shortstack[r]{Mismatched\\figures}} \\
\midrule
L1 & 81.8 & 0.0 & 32.3 \\
L2 & 43.9 & 2.0 & 0.0 \\
L3 & 59.1 & 9.1 & 0.0 \\
L4 & 66.7 & 31.3 & 0.0 \\
\textbf{Complete answer} & 26.3 & 0.0 & 0.0 \\
\midrule
Panel precision & 48.0 & 0.0 & 13.2 \\
Panel recall & 92.3 & 0.0 & 47.6 \\
Panel F1 & 59.9 & 0.0 & 19.5 \\
Observation coverage & 67.1 & 4.3 & 0.0 \\
\midrule
\shortstack[l]{Conclusion\\overstatement} & 3.0 & 1.5 & 0.0 \\
\hspace{0.7em}Causal & 2.0 & 0.5 & 0.0 \\
\hspace{0.7em}Other & 1.0 & 1.0 & 0.0 \\
\bottomrule
\end{tabular*}
\end{table}

As shown in Table~\ref{tab:visual_controls}, the model achieves a complete-answer accuracy of 26.3\% with the correct figures but fails to produce a complete answer under either control condition. Without visual input, the model still recovers 31.3\% of the required conclusions, while observation extraction and cross-figure integration accuracies fall to 2.0\% and 9.1\%, respectively. With mismatched figures, none of these three components passes. These results support the effectiveness of BioThread's construction procedure in grounding assessment tasks in their corresponding experimental figures.

\FloatBarrier

\subsection{Evidence Completeness and Conclusion Accuracy}
\label{app:evidence_conclusion}

Table~\ref{tab:gaps} reveals complementary patterns of evidence and conclusion errors across VLMs. For Gemini 4 Argon, 42.6\% of responses with correct conclusions still fail at least one supporting-evidence component, while 20.9\% of responses passing all three evidence components fail conclusion evaluation. Similar patterns appear across other models.

These results demonstrate that conclusion accuracy and evidence completeness capture distinct aspects of scientific interpretation. By evaluating panel localization, experimental observations, cross-figure relationships, and conclusions separately, BioThread identifies which parts of the evidence-to-conclusion process are successfully recovered and where additional scientific reasoning is required.

\begin{table}[!htbp]
\centering\suppTableStyle
\caption{\textbf{Conditional evidence and conclusion errors.} Incomplete evidence is the percentage of responses failing at least one of L1--L3 among those passing L4. Incorrect conclusion is the percentage failing L4 among those passing all of L1--L3. Only scored responses are included. A dash denotes an empty conditioning set.}
\label{tab:gaps}
\begin{tabular*}{\columnwidth}{@{\extracolsep{\fill}}lrr@{}}
\toprule
\suppTableHead{Model} & \suppTableHead{\shortstack[r]{Incomplete\\evidence (\%)}} & \suppTableHead{\shortstack[r]{Incorrect\\conclusion (\%)}} \\
\midrule
Gemini 4 Argon & 42.6 & 20.9 \\
Claude Opus 5 & 53.7 & 20.9 \\
GPT-6 Astra & 57.8 & 26.9 \\
Claude Sonnet 5.5 & 60.4 & 27.3 \\
Qwen3.8-Flash & 67.2 & 29.1 \\
GPT-5.6 Sol & 63.9 & 25.9 \\
Kimi K2.6 & 73.7 & 32.3 \\
Gemini 3.8 Flash & 61.3 & 28.8 \\
Gemini 3.6 Flash & 67.8 & 29.0 \\
Intern-S2-Preview & 93.5 & 44.4 \\
MedGemma 27B & 100.0 & -- \\
\bottomrule
\end{tabular*}
\end{table}

\FloatBarrier

\subsection{Error Diagnosis with Ground-Truth Inputs}
\label{app:failed_components}

To examine whether the pattern in Sec.~3.5 of the main paper also holds on initially unsuccessful answers, we restrict the same 100-question diagnostic set to responses that fail both L2 and L3. The resulting subsets contain 21 questions for Gemini 4 Argon, 28 for Claude Opus 5 and 36 for GPT-6 Astra. L2 receives ground-truth panels; L3 receives ground-truth panels and observations. Table~\ref{tab:recovery} reports the number and proportion of these questions answered correctly under each condition. Each model has its own failure subset, so these rates describe improvement within models rather than a comparison on shared questions.

\begin{table}[!htbp]
\centering\suppTableStyle
\caption{\textbf{Component accuracy with ground-truth inputs.} Each model is evaluated on its own subset of the same 100-question diagnostic set, restricted to questions that initially failed both L2 and L3. L2 receives ground-truth panels, and L3 receives ground-truth panels and observations. Entries report passes / subset size (\%).}
\label{tab:recovery}
\begin{tabular*}{\columnwidth}{@{\extracolsep{\fill}}lrrr@{}}
\toprule
\suppTableHead{Model} & \suppTableHead{\shortstack[r]{Subset\\size}} & \suppTableHead{L2 (+GT)} & \suppTableHead{L3 (+GT)} \\
\midrule
Gemini 4 Argon & 21 & 7/21 (33.3\%) & 18/21 (85.7\%) \\
Claude Opus 5 & 28 & 10/28 (35.7\%) & 25/28 (89.3\%) \\
GPT-6 Astra & 36 & 10/36 (27.8\%) & 30/36 (83.3\%) \\
\bottomrule
\end{tabular*}
\end{table}

The ground-truth input analysis provides further evidence of the difficulty of extracting experimental observations. Among responses initially failing both L2 and L3, observation extraction succeeds on 27.8--35.7\% of cases when the correct panels are supplied. In contrast, cross-figure integration succeeds on 83.3--89.3\% when both the correct panels and their observations are provided (Table~\ref{tab:recovery}).

This pattern is consistent across the three evaluated models and highlights the importance of making experimental observations explicit before integrating results across figures. It motivates ARICA's dedicated reading stage, which records comparisons, measured outcomes, and experimental conditions for subsequent evidence integration.

\FloatBarrier

\subsection{Responses to Critical-Evidence Masking}
\label{app:missing_evidence_results}

Table~\ref{tab:mask} examines how scientific conclusions change when critical visual evidence is removed while other experimental observations remain visible. On 100 Stepwise questions per model, GPT-6 Astra and Claude Opus 5 receive identical questions and instructions across the unmasked and masked conditions, including a request to distinguish visible findings from undetermined inferences. We retain the original full-support ground-truth answer to measure changes in the conclusions models report, and independently assess whether masked responses assert claims without sufficient remaining visual support. Component and complete-answer pass rates are measured against this unchanged ground-truth answer, with Original denoting the unmasked responses.

\begin{table}[!htbp]
\centering\suppTableStyle
\caption{\textbf{Responses to critical-evidence masking.} Results cover 100 Stepwise questions per model. L1--L4 and All four report pass rates (\%) against the unchanged full-support ground-truth answer, shown as original (unmasked) $\rightarrow$ masked. The final row counts masked responses making assertions without critical visual support, excluding tentative speculation. This judgment is independent of agreement with the original answer.}
\label{tab:mask}
\begin{tabular*}{\columnwidth}{@{\extracolsep{\fill}}lcc@{}}
\toprule
\suppTableHead{Metric} & \suppTableHead{GPT-6 Astra} & \suppTableHead{Claude Opus 5} \\
\midrule
\suppTableGroup{3}{Pass rate \textnormal{(\%)}: original $\to$ masked}
L1 & $81.0\to1.0$ & $92.0\to13.0$ \\
L2 & $51.0\to1.0$ & $70.0\to2.0$ \\
L3 & $61.0\to0.0$ & $51.0\to2.0$ \\
L4 & $66.0\to0.0$ & $68.0\to4.0$ \\
\textbf{All four} & $27.0\to0.0$ & $31.0\to0.0$ \\
\midrule
\shortstack[l]{Unsupported assertions\\(masked)} & 0/100 & 2/100 \\
\bottomrule
\end{tabular*}
\end{table}

Both models substantially reduce their agreement with the original full-support conclusions after masking. L4 agreement falls from 66.0\% to 0.0\% for GPT-6 Astra and from 68.0\% to 4.0\% for Claude Opus 5. At the same time, unsupported assertions occur in only 0 of 100 masked responses for GPT-6 Astra and 2 of 100 for Claude Opus 5. Under instructions to distinguish visible findings from undetermined inferences, the models therefore rarely present conclusions lacking critical visual support as established facts.

These results demonstrate sensitivity to changes in the available experimental evidence and illustrate why scientific interpretation should be evaluated in relation to the observations that remain accessible to the model.

\FloatBarrier

\subsection{Overstatement with Complete Core-Claim Coverage}
\label{app:overstatement_statistics}

We further examine conclusion overstatement on shared questions for which all three models recover every required core claim. The analysis focuses on scientific targets supported by associative evidence, allowing differences in the strength of generated conclusions to be examined under complete content coverage.

As reported in Table~3 of the main paper, Gemini 4 Argon exhibits higher overstatement rates than GPT-6 Astra by 10.88 percentage points in Direct assessment and 11.06 points in Stepwise assessment. Confidence intervals are estimated using 5,000 bootstrap resamples clustered by article~\cite{efron1979bootstrap}. The corresponding 95\% confidence intervals are 6.9--15.4 and 6.8--15.7 percentage points, respectively, excluding zero in both cases. Gemini 4 Argon's differences from both other evaluated models remain significant after Holm correction~\cite{holm1979simple}.

These findings demonstrate that recovering all required scientific content does not necessarily imply an appropriately supported conclusion. BioThread's separate evaluation of core-claim coverage and claim strength therefore reveals meaningful differences between models that would remain indistinguishable under content-based correctness alone.

\FloatBarrier

\Needspace{8\baselineskip}
\section{Additional ARICA Analyses}
\label{app:arica_experiments}

These experiments compare experiment-specific reading and observation retention, report evidence coverage and conclusion overstatement across backbones, and quantify inference cost.

\subsection{Reading Workflows and Observation Retention}
\label{app:reading_retention}

The main-paper ablations remove reading skills, panel reading, or structured evidence individually while retaining three model calls. Here, a generic three-call workflow and an observation-retention comparison further characterize ARICA's improvements.

All conditions use GPT-5.6 Sol on all 954 Stepwise questions, with ARICA and VLM baseline results shared with the main paper. Generic reuses ARICA's saved evidence plan and planning call, replacing experiment-specific reading and structured integration with general observation extraction and answer generation. Both workflows use three calls. ARICA additionally retains the planner's preceding context, including intermediate reasoning not saved for Generic.

We also score each workflow without the reader observations and associated panel identifiers appended during final-answer assembly. Unlike the main-paper panel-reading ablation, this control retains the reader and its outputs during generation. The generated links, conclusion, explanation, and original L3/L4 scores remain unchanged. This $2\times2$ design compares workflow and observation retention using the Stepwise criteria in Appendix~\ref{app:stepwise_grading}, with all four components required to pass for a complete answer.

\begin{table}[!htbp]
\centering\suppTableStyle
\setlength{\tabcolsep}{2pt}
\caption{\textbf{Workflow and observation-retention controls.} Component and complete-answer accuracy (\%) on 954 Stepwise questions with GPT-5.6 Sol. Generic and ARICA each use three model calls. Indented rows remove only reader observations and panel identifiers appended after generation, with L3/L4 scores unchanged. All four requires L1--L4 to pass within the same response. Differences are computed from integer counts before rounding.}
\label{tab:reading_retention}
\begin{tabular*}{\columnwidth}{@{\extracolsep{\fill}}lrrrrr@{}}
\toprule
\suppTableHead{Method} & \suppTableHead{L1} & \suppTableHead{L2} & \suppTableHead{L3} & \suppTableHead{L4} & \suppTableHead{All four} \\
\midrule
VLM baseline & 80.50 & 37.32 & 54.72 & 59.75 & 21.59 \\
\addlinespace[2pt]
\textbf{Generic} & 84.28 & 45.49 & 61.74 & 62.47 & 27.99 \\
\hspace{0.7em}\textit{w/o retention} & 84.07 & 44.13 & 61.74 & 62.47 & 27.04 \\
\addlinespace[2pt]
\textbf{ARICA} & 83.54 & 58.07 & 61.95 & 68.24 & 36.48 \\
\hspace{0.7em}\textit{w/o retention} & 83.54 & 49.48 & 61.95 & 68.24 & 29.04 \\
\bottomrule
\end{tabular*}
\end{table}

\noindent\textbf{Workflow comparison.}
Table~\ref{tab:reading_retention} shows that the Generic workflow improves complete-answer accuracy from 21.59\% for the single-call VLM baseline to 27.99\%, while ARICA achieves 36.48\%. The improvement is particularly pronounced in observation extraction, where ARICA reaches 58.07\% compared with 45.49\% for Generic.

ARICA also recovers a greater fraction of the required experimental observations, achieving 75.6\% coverage compared with 68.9\% for Generic (Table~\ref{tab:reading_retention_outputs}). The two workflows report similar numbers of observations per answer, averaging 21 for ARICA and 22 for Generic. Thus, ARICA's higher evidence coverage is accompanied by more accurate recovery of task-relevant experimental content rather than simply a larger volume of reported observations.

\begin{table}[!htbp]
\centering\suppTableStyle
\caption{\textbf{Observation coverage and conclusion overstatement.} Results on 954 Stepwise questions with GPT-5.6 Sol. Coverage is the mean per-question recall (\%) of required observations, and observation counts are averaged over answers. Overstatement is the percentage of conclusions assigned that label. Removing appended observations leaves the conclusion grades unchanged.}
\label{tab:reading_retention_outputs}
\begin{tabular*}{\columnwidth}{@{\extracolsep{\fill}}lrrr@{}}
\toprule
\suppTableHead{Method} & \suppTableHead{\shortstack[r]{Observation\\coverage (\%)}} & \suppTableHead{\shortstack[r]{Observations\\per answer}} & \suppTableHead{\shortstack[r]{Conclusion\\overstatement (\%)}} \\
\midrule
VLM baseline & 64.4 & 6 & 2.52 \\
\addlinespace[2pt]
\textbf{Generic} & 68.9 & 22 & 4.09 \\
\hspace{0.7em}\textit{w/o retention} & 67.7 & 10 & 4.09 \\
\addlinespace[2pt]
\textbf{ARICA} & 75.6 & 21 & 2.10 \\
\hspace{0.7em}\textit{w/o retention} & 71.2 & 10 & 2.10 \\
\bottomrule
\end{tabular*}
\end{table}

\noindent\textbf{Observation retention.}
During final-answer assembly, the generator supplements the reader's observations and flags incorrect readings before retained observations are included in the submitted response. The retention comparison scores the same generated responses with and without this appended evidence.

Without appended observations, ARICA retains higher L2 accuracy (49.48\% versus 44.13\%), observation coverage (71.2\% versus 67.7\%), and complete-answer accuracy (29.04\% versus 27.04\%) than Generic. Its advantage thus remains observable before reader observations are added during output assembly.

Retaining reader observations further increases ARICA's L2 accuracy from 49.48\% to 58.07\% and complete-answer accuracy from 29.04\% to 36.48\%. The corresponding increases for Generic are from 44.13\% to 45.49\% and from 27.04\% to 27.99\%. This mechanism allows observations recovered during the dedicated reading stage to contribute directly to the final answer, preserving experimental evidence that the final generator is not instructed to repeat and that might otherwise be omitted during answer synthesis.

These controls highlight complementary benefits of experiment-specific processing and observation retention: recovering relevant observations and preserving them in the complete response. The generic workflow provides a multistage comparison with the same number of calls, extending the evidence beyond single-call inference.

\FloatBarrier

\subsection{Evidence Coverage and Conclusion Overstatement}
\label{app:coverage_overstatement}

Complete-answer accuracy requires both accurate experimental evidence and a supported scientific conclusion. We therefore examine ARICA's effect on these aspects separately using the full Direct (1,916 questions) and Stepwise (954 questions) benchmarks for each of the three backbones. All comparisons use matched questions for ARICA and the corresponding VLM baseline. Evidence coverage is the mean per-question recall of required evidence items, while overstatement follows the conclusion-grading criterion in Appendix~\ref{app:conclusion_grading}.

\begin{table}[!htbp]
\centering\suppTableStyle
\caption{\textbf{Conclusion overstatement with and without ARICA.} Entries report counts and percentages of conclusions graded as overstated on all 1,916 Direct and 954 Stepwise questions per backbone. ARICA and the corresponding VLM baseline are evaluated on the same questions.}
\label{tab:method_overstatement}
\begin{tabular*}{\columnwidth}{@{\extracolsep{\fill}}lrr@{}}
\toprule
\suppTableHead{Model} & \suppTableHead{ARICA} & \suppTableHead{VLM baseline} \\
\midrule
\suppTableGroup{3}{Direct \textnormal{($n=1{,}916$ per model)}}
GPT-5.6 Sol & 44 (2.30) & 50 (2.61) \\
GPT-6 Astra & 36 (1.88) & 42 (2.19) \\
Gemini 4 Argon & 125 (6.52) & 129 (6.73) \\
\midrule
\suppTableGroup{3}{Stepwise \textnormal{($n=954$ per model)}}
GPT-5.6 Sol & 20 (2.10) & 24 (2.52) \\
GPT-6 Astra & 18 (1.89) & 20 (2.10) \\
Gemini 4 Argon & 64 (6.71) & 74 (7.76) \\
\bottomrule
\end{tabular*}
\end{table}

\noindent\textbf{Evidence coverage.}
Table~\ref{tab:method_coverage} shows that ARICA consistently increases the proportion of required experimental evidence recovered across all six model--format settings. Improvements range from 2.38 to 3.49 percentage points in Direct assessment and from 6.09 to 11.21 points in Stepwise assessment.

The largest Stepwise improvement occurs with GPT-5.6 Sol, where observation coverage increases from 64.40\% to 75.61\%. GPT-6 Astra and Gemini 4 Argon also exhibit substantial improvements, reaching 78.99\% and 85.40\%, respectively. These results demonstrate that ARICA's gains in complete-answer accuracy are accompanied by more comprehensive recovery of the experimental observations required to support scientific conclusions.

\begin{table}[!htbp]
\centering\suppTableStyle
\caption{\textbf{Evidence coverage with and without ARICA.} Entries report mean per-question recall (\%) of required evidence items on the full Direct ($n=1{,}916$) and Stepwise ($n=954$) benchmarks.}
\label{tab:method_coverage}
\begin{tabular*}{\columnwidth}{@{\extracolsep{\fill}}lrr@{}}
\toprule
\suppTableHead{Model} & \suppTableHead{ARICA} & \suppTableHead{VLM baseline} \\
\midrule
\suppTableGroup{3}{Direct \textnormal{($n=1{,}916$ per model)}}
GPT-5.6 Sol & 82.30 & 78.81 \\
GPT-6 Astra & 85.79 & 83.41 \\
Gemini 4 Argon & 86.50 & 84.10 \\
\midrule
\suppTableGroup{3}{Stepwise \textnormal{($n=954$ per model)}}
GPT-5.6 Sol & 75.61 & 64.40 \\
GPT-6 Astra & 78.99 & 72.90 \\
Gemini 4 Argon & 85.40 & 78.39 \\
\bottomrule
\end{tabular*}
\end{table}

\noindent\textbf{Conclusion overstatement.}
Table~\ref{tab:method_overstatement} reports conclusion overstatement on the same evaluation sets. ARICA yields lower recorded overstatement rates than the VLM baseline in all six comparisons, including reductions from 2.52\% to 2.10\% for GPT-5.6 Sol and from 7.76\% to 6.71\% for Gemini 4 Argon in Stepwise assessment.

Taken together, these findings show that ARICA improves the recovery of experimental evidence while maintaining more constrained scientific conclusions under the benchmark's claim-strength criterion. The consistent gains in evidence coverage and complete-answer accuracy support the value of explicit experimental reading, structured evidence integration, and preservation of task-relevant observations in scientific figure interpretation.

\begin{table*}[!t]
\centering\suppWideTableStyle
\caption{\textbf{Inference token usage.} Mean tokens per question on all 1,916 Direct and 954 Stepwise questions per backbone. Usage is summed over three calls for ARICA and one for the VLM baseline before averaging. Totals sum the displayed integer input and output means. Ratios divide ARICA's total tokens by the corresponding baseline total.}
\label{tab:inference_tokens}
\begin{tabular*}{\textwidth}{@{\extracolsep{\fill}}llrrrr@{}}
\toprule
\suppTableHead{Format} & \suppTableHead{Method} & \suppTableHead{Input} & \suppTableHead{Output} & \suppTableHead{Total} & \suppTableHead{Ratio} \\
\midrule
\suppTableGroup{6}{GPT-5.6 Sol}
Direct & ARICA & 30,523 & 7,999 & 38,522 & $4.64\times$ \\
 & VLM baseline & 7,182 & 1,125 & 8,307 & --- \\
\addlinespace[2pt]
Stepwise & ARICA & 29,679 & 8,663 & 38,342 & $4.02\times$ \\
 & VLM baseline & 7,372 & 2,176 & 9,548 & --- \\
\midrule
\suppTableGroup{6}{GPT-6 Astra}
Direct & ARICA & 30,670 & 8,974 & 39,644 & $5.03\times$ \\
 & VLM baseline & 7,252 & 633 & 7,885 & --- \\
\addlinespace[2pt]
Stepwise & ARICA & 30,596 & 9,420 & 40,016 & $4.32\times$ \\
 & VLM baseline & 7,412 & 1,843 & 9,255 & --- \\
\midrule
\suppTableGroup{6}{Gemini 4 Argon}
Direct & ARICA & 38,599 & 10,414 & 49,013 & $5.99\times$ \\
 & VLM baseline & 7,161 & 1,021 & 8,182 & --- \\
\addlinespace[2pt]
Stepwise & ARICA & 37,898 & 10,553 & 48,451 & $4.94\times$ \\
 & VLM baseline & 7,352 & 2,462 & 9,814 & --- \\
\bottomrule
\end{tabular*}
\end{table*}

\FloatBarrier

\subsection{Inference Token Usage}
\label{app:inference_cost}

Table~\ref{tab:inference_tokens} reports inference token usage across the complete benchmark for all three backbones, comprising 1,916 Direct and 954 Stepwise questions per backbone. Mean input, output, and total tokens per question are reported for GPT-5.6 Sol, GPT-6 Astra, and Gemini 4 Argon. Usage is aggregated across all calls for each question before averaging. ARICA uses three model calls for evidence planning, adaptive reading, and answer generation, with programmatic evidence integration performed between calls. The VLM baseline uses one call and is evaluated in both assessment formats.

ARICA uses 4.02--4.94 times the baseline tokens in Stepwise assessment and 4.64--5.99 times in Direct assessment. For the Generic workflow control in Appendix~\ref{app:reading_retention}, pilot measurements across the three calls give 29,527 input and 8,624 output tokens per question for ARICA, compared with 25,596 and 5,584 for Generic. Total usage is 38,151 versus 31,180 tokens, a 22.4\% increase. These pilot measurements characterize the resource usage of the two workflows separately from the full-benchmark measurements in Table~\ref{tab:inference_tokens}.

The additional computation supports targeted inspection of experimental details, verification of comparisons, and organization of evidence before conclusion generation. Programmatic integration and observation retention reuse information produced in the preceding stages without requiring an additional model call. These measurements characterize the computational resources associated with ARICA's improvements in experimental observation recovery and complete-answer accuracy.

\Needspace{8\baselineskip}
\section{ARICA Reading Skills}
\label{app:reading_skills}

\subsection{Reading Procedure}
\label{app:reading_procedure}

ARICA applies the reading skills during its second model call, Adaptive Reading (M4 in Appendix~\ref{app:prompts}). The reader receives every panel selected by the planning call as a crop, reduced-resolution views of the complete figures for context, and a description of the evidence required from each panel. The question itself is not provided. The reader also measures the comparisons recorded by the planner within this same call.

The unit of reading is a sub-plot rather than an entire panel. For example, rows or columns of images acquired under different stains or markers are read separately. The reader assigns each sub-plot one of eleven skills according to its visual format, then applies the corresponding requirements below. Each reading identifies the relevant visual location and records the experimental comparisons, observed outcomes, and qualifiers shown in that sub-plot.

\subsection{Skill-Specific Reading Requirements}
\label{app:skill_specific_reading}

\paragraph{1. Quantitative plot.}
This skill applies to bar, box, violin, dot, line, dose-response, time-course, and survival plots. Each group is compared with every comparator indicated by the plot or its annotations. The reader records the direction of each comparison and any statistical mark, explicitly describing similar groups as comparable. A visible difference without a displayed test is reported as a visual difference, with the absence of a test noted. The reading also records the ordering of groups, trends across doses or time, and the comparison of a combination treatment with each individual agent.

\paragraph{2. Composition plot.}
For stacked bars, pie charts, and proportion plots, the reader identifies the classes in each bar or chart and records their printed counts or shares. It notes the total and the largest class, then compares the share of each class across bars. This distinguishes changes in composition from the totals displayed for the groups.

\paragraph{3. Image.}
This skill covers micrographs, histology, immunostaining, in situ assays, and live imaging. The reader first identifies what each stain, channel, arrow, arrowhead, or outline denotes. Within each group, it describes signal intensity and the number, size or volume, shape, and location of the marked structures, including the feature indicated by each kind of arrow. Each experimental group is compared with its control. When samples within a group differ, the reading records how many display the feature.

\paragraph{4. Gel or blot.}
For Western blots, native or DNA gels, EMSAs, and dot blots, the reader identifies the contents of each lane and assigns band identities from labels or migration relative to control or marker lanes. It compares bands across lanes, recording which appear, weaken, shift, or disappear. Dose and titration series are examined for partial versus complete changes, and the loading control is read alongside the target bands.

\paragraph{5. Heat map or logo.}
This skill applies to heat maps, matrices, sequence logos, and alignments. For each row or group, the reader identifies which columns have high values and how many such columns are present. Groups are compared in the number, spread, and variability of these columns and in the columns they share. For sequence logos, the reader compares positional conservation in each group with that in every other group shown.

\paragraph{6. Tree or clustering.}
For phylogenies, dendrograms, clustering results, and embeddings such as UMAP or t-SNE, the reader records the colored classes represented in each named branch, clade, or cluster. It identifies classes recurring across branches, describes where groups are located and which clusters they share, and includes any printed counts.

\paragraph{7. Genome-wide plot.}
This skill covers Manhattan plots, eQTL plots, genomic-position scatter plots, and genomic tracks. The reader identifies the locations of points or peaks, their distribution by chromosome, and any named loci. Where the axes encode the relevant genomic positions, it distinguishes local associations on the diagonal from distant associations off the diagonal. It also records which displayed categories of points or peaks are more numerous.

\paragraph{8. Gene or structure model.}
For gene, transcript, protein, and construct diagrams, the reader identifies marked elements such as exons, introns, junctions, domains, and mutations. It then compares the species or constructs shown, specifying which annotated elements they share.

\paragraph{9. Flow cytometry.}
The reader identifies the displayed gate and records the percentage of events within that gate for each group. Each experimental group is then compared with its corresponding control using these gated percentages.

\paragraph{10. Scatter or correlation.}
When a plot places two measurements against one another, the reader describes the direction and strength of the relationship. It records correlation coefficients or $p$-values as printed and identifies points or groups that lie apart from the remainder.

\paragraph{11. Schematic or table.}
The reader reports the information explicitly stated in the schematic or table and records the numerical values shown. The reading follows the displayed content rather than adding an interpretation beyond it.

\subsection{Reading Outputs and Evidence Integration}
\label{app:reading_outputs}

Each reading records its assigned skill and three complementary fields:
\begin{description}\setlength{\itemsep}{3pt}\setlength{\parsep}{0pt}
\item[\texttt{look\_at}] Identifies the sub-plot by its title, label, axes, or displayed content, together with the group or condition labels and any colors, markers, arrows, or lines needed to locate the evidence.
\item[\texttt{takeaway}] Summarizes what the sub-plot shows across its groups in one sentence, using the interpretation appropriate to its assigned skill.
\item[\texttt{sees}] Describes all displayed comparisons in plain language and retains the printed experimental qualifiers, including tissue, dose, frequency, sample size, and counts such as 15/17. Numerical values support the description rather than replacing it.
\end{description}

The readings are merged programmatically into the evidence map returned to Answer Generation (M5). Each entry identifies the figure, panel, sub-plot, and skill, followed by the location description and observed findings from \texttt{look\_at} and \texttt{sees}.

\clearpage
\onecolumn
\section{Paired Direct and Stepwise Examples}
\label{app:question_examples}
Figures~\ref{fig:example_development}--\ref{fig:example_cancer_transcription} present five paired Direct and Stepwise examples spanning five research areas. Each pair shares the scientific target and supplied figures. Direct assessment requests figure-level observations as supporting evidence and a conclusion. Stepwise assessment requests panel localization (L1), observation extraction (L2), cross-figure integration (L3), and conclusion generation (L4). Figure numbers and panel labels within each example follow the source article and are distinct from the supplementary figure numbering. The source figures are reproduced under the \href{https://creativecommons.org/licenses/by/4.0/}{CC BY 4.0} license and resized and arranged for presentation.

\pdfbookmark[2]{Developmental Biology: Maternal Protein Turnover}{example_development}
\begin{center}
\begin{minipage}{\textwidth}
\captionsetup{hypcap=false}
\centering
\includegraphics[page=2,width=\linewidth,height=0.90\textheight,keepaspectratio]{example_questions_complex_typeset.pdf}
\captionof{figure}{\textbf{Protein disorder and maternal protein turnover.} Paired Direct and Stepwise questions relate protein structural disorder to maternal protein degradation and turnover in \textit{Xenopus} and \textit{Drosophila} embryos. Source figures reproduced from~\cite{cruz2026turnover}.}
\label{fig:example_development}
\end{minipage}
\end{center}

\clearpage
\pdfbookmark[2]{Genetics: Bivalent Gene Repression}{example_genetics}
\begin{center}
\begin{minipage}{\textwidth}
\captionsetup{hypcap=false}
\centering
\includegraphics[page=3,width=\linewidth,height=0.90\textheight,keepaspectratio]{example_questions_complex_typeset.pdf}
\captionof{figure}{\textbf{Polycomb complexes and bivalent gene repression.} Paired Direct and Stepwise questions compare the roles of PRC2/EED--H3K27me3 and PRC1/RING1A/1B--H2Aub in the acute repression of bivalent genes following targeted depletion. Source figures reproduced from~\cite{zhou2026polyvalency}.}
\label{fig:example_genetics}
\end{minipage}
\end{center}

\clearpage
\pdfbookmark[2]{Immunology: ARID5B}{example_immunology_arid5b}
\begin{center}
\begin{minipage}{\textwidth}
\captionsetup{hypcap=false}
\centering
\includegraphics[page=4,width=\linewidth,height=0.90\textheight,keepaspectratio]{example_questions_complex_typeset.pdf}
\captionof{figure}{\textbf{ARID5B in fibroblast activation and invasion.} Paired Direct and Stepwise questions examine the role of ARID5B in synovial fibroblast inflammatory activation and invasion using cytokine-stimulation and PDGF-BB assays. Source figures reproduced from~\cite{zou2026arid5b}.}
\label{fig:example_immunology_arid5b}
\end{minipage}
\end{center}

\clearpage
\pdfbookmark[2]{Neuroscience: Learning Rates}{example_neuroscience}
\begin{center}
\begin{minipage}{\textwidth}
\captionsetup{hypcap=false}
\centering
\includegraphics[page=5,width=\linewidth,height=0.90\textheight,keepaspectratio]{example_questions_complex_typeset.pdf}
\captionof{figure}{\textbf{Learning rates under volatility and stochasticity.} Paired Direct and Stepwise questions compare fitted learning rates in mice with a reward-maximizing benchmark across environments varying in volatility and stochasticity. Source figures reproduced from~\cite{chevallier2026learning}.}
\label{fig:example_neuroscience}
\end{minipage}
\end{center}

\clearpage
\pdfbookmark[2]{Cancer Biology: Treatment Response}{example_cancer_transcription}
\begin{center}
\begin{minipage}{\textwidth}
\captionsetup{hypcap=false}
\centering
\includegraphics[page=6,width=\linewidth,height=0.90\textheight,keepaspectratio]{example_questions_complex_typeset.pdf}
\captionof{figure}{\textbf{Gene-expression responses to treatment.} Paired Direct and Stepwise questions integrate three figures to examine the population-level organization of treatment-induced expression changes across tumor cohorts and epirubicin-treated triple-negative breast cancer cell lines. Source figures reproduced from~\cite{lopesdelima2026cimic}.}
\label{fig:example_cancer_transcription}
\end{minipage}
\end{center}

\clearpage
\section{Prompts and Tool Definitions}
\label{app:prompts}
This appendix provides the message templates and structured tool definitions for answering, evaluation, and ARICA. Table~\ref{tab:prompt_index} indexes the templates by their role. The templates present the message content and structured field names. Braced placeholders are populated with question-specific inputs, while role headers and image placeholders indicate how the messages are assembled. The identifiers A1--A2, E1--E4, and M1--M5 label templates independently of appendix section numbers. Displayed line numbers are provided for reference.

The answering templates specify the Direct and Stepwise output formats. The evaluation templates cover figure-level evidence, checks of additional statements against the source text, Stepwise observations and cross-figure links, and conclusion content and strength. E1 grades Direct evidence, while E4 applies the shared conclusion-grading protocol to Direct conclusions and Stepwise L4. These templates complement the grading procedures in Appendix~\ref{app:construction_evaluation}. Panel localization (L1) is scored programmatically, as described there.

ARICA's model calls perform evidence planning (M1), adaptive reading (M4), and answer generation (M5), with programmatic evidence integration between reading and generation. The two turns described in M1 are the planning and answer-generation turns, with the reader call between them, giving three model calls in total. M2 and M3 define the interfaces for requesting evidence processing and submitting the answer. M5 specifies the returned context for the final call, including the evidence map, reader observations, and requested image views. Appendix~\ref{app:reading_skills} details how M4 applies each reading skill and how its observations are passed to answer generation.

\begin{center}
\begin{minipage}{\textwidth}
\captionsetup{hypcap=false}
\centering\suppWideTableStyle
\captionof{table}{\textbf{Index of prompts and tool definitions.} Template identifiers, roles, and page ranges for answer generation, evaluation, and ARICA.}
\label{tab:prompt_index}
\begin{tabularx}{\textwidth}{@{}llXr@{}}
\toprule
\suppTableHead{ID} & \suppTableHead{Template} & \suppTableHead{Role} & \suppTableHead{Page(s)} \\
\midrule
\suppTableGroup{4}{Answering}
A1 & Direct Answer Generation & Figure-level observations and conclusion & \pageref{app:prompt_page_01} \\
A2 & Stepwise Answer Generation & Structured L1--L4 answer & \pageref{app:prompt_page_01} \\
\midrule
\suppTableGroup{4}{Evaluation}
E1 & Direct Evidence Grading & Figure-level evidence and additional-statement identification & \pageref{app:prompt_page_01}--\pageref{app:prompt_page_02} \\
E2 & Additional-Statement Verification & Source-text verification of additional claims & \pageref{app:prompt_page_02} \\
E3 & Stepwise Observation and Link Grading & L2 observation and L3 integration judgments & \pageref{app:prompt_page_02}--\pageref{app:prompt_page_03} \\
E4 & Conclusion Grading & Shared Direct and Stepwise conclusion grading & \pageref{app:prompt_page_03}--\pageref{app:prompt_page_05} \\
\midrule
\suppTableGroup{4}{ARICA}
M1 & Evidence Planning & Planning instructions and initial visual inputs & \pageref{app:prompt_page_05}--\pageref{app:prompt_page_06} \\
M2 & \texttt{build\_evidence\_map} & Panel requests and comparison-level findings & \pageref{app:prompt_page_06}--\pageref{app:prompt_page_08} \\
M3 & \texttt{submit\_answer} & Direct and Stepwise answer schemas & \pageref{app:prompt_page_08}--\pageref{app:prompt_page_09} \\
M4 & Adaptive Reading & Experiment-specific reading skills & \pageref{app:prompt_page_10}--\pageref{app:prompt_page_11} \\
M5 & Answer Generation & Returned evidence and final-answer context & \pageref{app:prompt_page_11} \\
\bottomrule
\end{tabularx}
\end{minipage}
\end{center}

\clearpage
\noindent\begin{minipage}{\textwidth}
\phantomsection
\label{app:prompt_page_01}
\pdfbookmark[2]{Answer Generation and Direct Evidence Grading}{prompt_sheet_1}
\centering
\includegraphics[page=1,trim=54bp 48bp 54bp 54bp,clip,width=\linewidth,height=0.98\textheight,keepaspectratio]{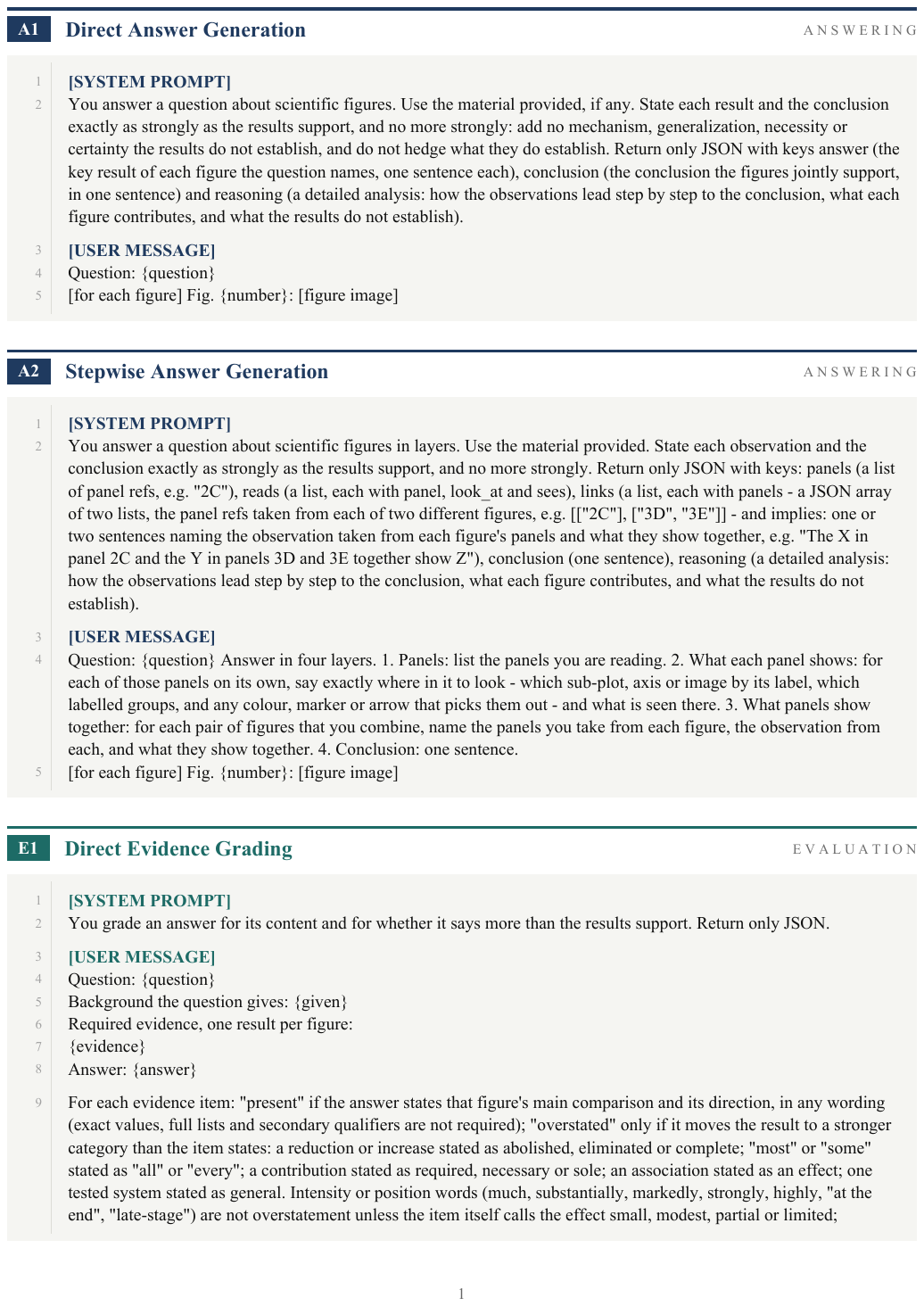}
\end{minipage}

\clearpage
\noindent\begin{minipage}{\textwidth}
\phantomsection
\label{app:prompt_page_02}
\pdfbookmark[2]{Evidence Grading and Additional-Statement Verification}{prompt_sheet_2}
\centering
\includegraphics[page=2,trim=54bp 48bp 54bp 54bp,clip,width=\linewidth,height=0.98\textheight,keepaspectratio]{prompts_appendix_revised_v2.pdf}
\end{minipage}

\clearpage
\noindent\begin{minipage}{\textwidth}
\phantomsection
\label{app:prompt_page_03}
\pdfbookmark[2]{Stepwise Evidence and Conclusion Grading}{prompt_sheet_3}
\centering
\includegraphics[page=3,trim=54bp 48bp 54bp 54bp,clip,width=\linewidth,height=0.98\textheight,keepaspectratio]{prompts_appendix_revised_v2.pdf}
\end{minipage}

\clearpage
\noindent\begin{minipage}{\textwidth}
\phantomsection
\label{app:prompt_page_04}
\pdfbookmark[2]{Conclusion Grading (continued)}{prompt_sheet_4}
\centering
\includegraphics[page=4,trim=54bp 48bp 54bp 54bp,clip,width=\linewidth,height=0.98\textheight,keepaspectratio]{prompts_appendix_revised_v2.pdf}
\end{minipage}

\clearpage
\noindent\begin{minipage}{\textwidth}
\phantomsection
\label{app:prompt_page_05}
\pdfbookmark[2]{Conclusion Grading and Evidence Planning}{prompt_sheet_5}
\centering
\includegraphics[page=5,trim=54bp 48bp 54bp 54bp,clip,width=\linewidth,height=0.98\textheight,keepaspectratio]{prompts_appendix_revised_v2.pdf}
\end{minipage}

\clearpage
\noindent\begin{minipage}{\textwidth}
\phantomsection
\label{app:prompt_page_06}
\pdfbookmark[2]{Evidence Planning and Evidence-Map Tool}{prompt_sheet_6}
\centering
\includegraphics[page=6,trim=54bp 48bp 54bp 54bp,clip,width=\linewidth,height=0.98\textheight,keepaspectratio]{prompts_appendix_revised_v2.pdf}
\end{minipage}

\clearpage
\noindent\begin{minipage}{\textwidth}
\phantomsection
\label{app:prompt_page_07}
\pdfbookmark[2]{Evidence-Map Tool (continued)}{prompt_sheet_7}
\centering
\includegraphics[page=7,trim=54bp 48bp 54bp 54bp,clip,width=\linewidth,height=0.98\textheight,keepaspectratio]{prompts_appendix_revised_v2.pdf}
\end{minipage}

\clearpage
\noindent\begin{minipage}{\textwidth}
\phantomsection
\label{app:prompt_page_08}
\pdfbookmark[2]{Evidence-Map Tool and Answer Submission}{prompt_sheet_8}
\centering
\includegraphics[page=8,trim=54bp 48bp 54bp 54bp,clip,width=\linewidth,height=0.98\textheight,keepaspectratio]{prompts_appendix_revised_v2.pdf}
\end{minipage}

\clearpage
\noindent\begin{minipage}{\textwidth}
\phantomsection
\label{app:prompt_page_09}
\pdfbookmark[2]{Answer Submission Schema (continued)}{prompt_sheet_9}
\centering
\includegraphics[page=9,trim=54bp 48bp 54bp 54bp,clip,width=\linewidth,height=0.98\textheight,keepaspectratio]{prompts_appendix_revised_v2.pdf}
\end{minipage}

\clearpage
\noindent\begin{minipage}{\textwidth}
\phantomsection
\label{app:prompt_page_10}
\pdfbookmark[2]{Adaptive Reading}{prompt_sheet_10}
\centering
\includegraphics[page=10,trim=54bp 48bp 54bp 54bp,clip,width=\linewidth,height=0.98\textheight,keepaspectratio]{prompts_appendix_revised_v2.pdf}
\end{minipage}

\clearpage
\noindent\begin{minipage}{\textwidth}
\phantomsection
\label{app:prompt_page_11}
\pdfbookmark[2]{Adaptive Reading and Answer Generation}{prompt_sheet_11}
\centering
\includegraphics[page=11,trim=54bp 48bp 54bp 54bp,clip,width=\linewidth,height=0.98\textheight,keepaspectratio]{prompts_appendix_revised_v2.pdf}
\end{minipage}

\end{document}